\PassOptionsToPackage{dvipsnames}{xcolor}
\documentclass[reqno, twocolumn, 10pt]{wlscirep}
 
\usepackage[T1]{fontenc}
\usepackage{mathtools}                    
\usepackage[p,lf]{cochineal}              
\usepackage[cochineal,vvarbb]{newtxmath}  
\usepackage[scale=0.88]{FiraSans}         
\usepackage[scale=0.88]{sourcecodepro}    
\usepackage{microtype}                    
 
\usepackage{xcolor}
\definecolor{NUred}{HTML}{C8102E}
\definecolor{NUmetal}{HTML}{A4804A}
\definecolor{BatlowRed}{HTML}{F19D6B}
 
\usepackage{graphicx}
\usepackage{adjustbox}
\usepackage{float}
\usepackage{placeins}
\usepackage{subcaption}
\usepackage{caption}
\usepackage{sidecap}
\sidecaptionvpos{figure*}{t}
\usepackage{booktabs}
\usepackage{multirow}
\usepackage{makecell}
\usepackage{tablefootnote}
 
\usepackage{csquotes}
\usepackage{enumitem}
\usepackage{nicefrac}
\usepackage{comment}
\usepackage[title]{appendix}
\usepackage{fancyhdr}
 
\usepackage[most]{tcolorbox}
\tcbset{
  enhanced,
  interior engine=standard,
  colframe=gray!60,
  colback=white,
  boxrule=1pt,
  left=14pt, right=0pt, top=6pt, bottom=6pt
}
\usepackage{algorithm}
\usepackage{algpseudocode}
\usepackage{listings}
 
\usepackage[sort]{natbib}
\usepackage{hyperref}  
\usepackage{doi}
\usepackage{cleveref}
\AddToHook{env/appendices/begin}{%
  \crefalias{section}{appendix}%
  \crefalias{subsection}{subappendix}%
}
 
\hypersetup{
  pdftitle    = {Argument Strength at Scale: Bayesian Relevance vs. Conditional Probability in Large Language Models},
  pdfauthor   = {Germans Savcisens, Branden Fitelson, Tina Eliassi-Rad},
  pdfsubject  = {Bayesian relevance vs. conditional probability as signals of argument soundness in LLMs},
  pdfkeywords = {large language models, argument strength, confirmation theory, Bayesian relevance, Kemeny-Oppenheim measure, LLM confidence, factual recall, scaling}
}
 
\DeclareMathOperator{\Prob}{P}
\DeclareMathOperator{\NProb}{\widetilde{{\Prob}}}
\DeclareMathOperator{\Rel}{R}
\DeclarePairedDelimiterX{\condp}[2]{(}{)}{#1 \nonscript\;\delimsize\vert\nonscript\; #2}
\DeclarePairedDelimiterX{\jointp}[2]{(}{)}{#1, #2}
\DeclarePairedDelimiter{\parens}{(}{)}
\newcommand{\score}[3]{\operatorname{#1}\condp{#2}{#3}}    
\newcommand{\scorem}[3]{\operatorname{#1}\jointp{#2}{#3}}  
\newcommand{\scorep}[2]{\operatorname{#1}\parens{#2}}      

\title{Argument Strength at Scale: Bayesian Relevance vs. Conditional Probability in Large Language Models}
\author[1,2*]{Germans Savcisens}
\author[3]{Branden Fitelson}
\author[1,2,4]{Tina Eliassi-Rad}

\affil[1]{\textsc{Khoury College of Computer Sciences}\\
Northeastern University\\
Boston, MA 02115, USA}

\affil[2]{\textsc{Network Science Institute}\\
Northeastern University\\
Boston, MA 02115, USA}

\affil[3]{\textsc{Department of Philosophy \& Religion}\\
Northeastern University\\
Boston, MA 02115, USA}

\affil[4]{\textsc{Santa Fe Institute}\\
Santa Fe, NM 87501, USA}

\affil[*]{\texttt{\href{mailto:germans@savcisens.com}{germans@savcisens.com}}}

\begin{abstract}
Given an input $X$, a large language model (LLM) outputs the probability $\score{\Prob}{Y}{X}$ that an output $Y$ will follow. 
An LLM uses such probabilities to generate text, and a user may interpret a high probability as confidence that the output is correct. Yet $\score{\Prob}{Y}{X}$ can be high even when  $X$ \textit{is not relevant to} the truth of $Y$.
Confirmation theory treats probability and relevance as two dimensions of argument strength. We adapt a relevance measure for LLMs and ask two questions: (1) Does the relevance score $\scorem{\Rel}{Y}{X}$ distinguish sound arguments from unsound ones better than probability $\score{\Prob}{Y}{X}$? Sound arguments are arguments with true completed sentences (e.g., $X=\mathrm{ }$``The capital of France is'' and $Y=\mathrm{ }$``Paris''). (2) How much overlap and absorption is there between probability and relevance (with respect to the task of separating sound from unsound arguments)? 
We answer these questions using 27 instruction-tuned LLMs from six families, ranging from $135$ million to $72$ billion parameters, and templated arguments built from \texttt{PopQA}. 
First, relevance distinguishes sound from unsound arguments better than probability alone in 26 of 27 LLMs (statistically significant in 22 with a 5\% significance level). The gap is largest among models with fewer than 2 billion total parameters, where average precision is 0.78 for relevance and $0.67$ for probability. Among LLMs with more than 13 billion parameters, the gap averages $0.03$.
Second, in LLMs with fewer than 2 billion total parameters, probability captures about 23\% of what relevance explains about whether an argument is sound. In LLMs with more than 13 billion parameters, that figure rises to 50\%. 
LLMs with more parameters tend to show greater overlap between probability and relevance scores. After accounting for similarities within model families, we find no clear evidence that vocabulary size or the LLMs' width-to-depth ratio explains this additional overlap.
\end{abstract}

\begin{document}
\flushbottom
\maketitle
\thispagestyle{empty}


\section{Introduction}
\label{sec:intro}

A large language model \(\mathcal{M}\) generates output by sequentially selecting tokens from a set of tokens that form its vocabulary \(\mathcal{V}\).
The LLM scores an output \(Y=(y_1,\dots,y_T)\) given the input \(X\) via the chain rule
\begin{equation}
\label{eq:cond-prob}
    \score{\Prob}{Y}{X} = \prod_{t=1}^{T} \score{\Prob}{y_t}{y_{<t},\, X} \text{ with } \Prob\in[0,1].
\end{equation}
We take these scores at face value as \emph{conditional probabilities}: \(\score{\Prob}{Y}{X}\in[0,1]\) tracks how likely \(Y\) is given \(X\).\footnote{In \Cref{sec:intro,sec:background}, \(\Prob\) is a probability function as employed in confirmation theory. From \Cref{sec:methods} on, \(\Prob\) denotes the length-normalized probability, \Cref{eq:ptp}, which serves as a proxy.}
\(\score{\Prob}{Y}{X}\) acts as the strength of the \emph{argument} \(X \therefore Y\), with the input \(X\) as premise and the output \(Y\) as conclusion.
Typical decoding methods select outputs that yield higher \(\score{\Prob}{Y}{X}\), and the same score is interpreted as the LLM's confidence~\citep{jiang2021calibration,kadavath2021language}.

Confirmation theory~\citep{carnap1962logical,fitelson1999plurality}, however, specifies two dimensions of argument strength.
The first is \textbf{probability}: how \textit{likely} the conclusion \(Y\) is given the premise \(X\).
The second is \textbf{relevance}: whether \(X\) makes \(Y\) more likely.
Probability alone does not guarantee that \(X\) provides \emph{evidential support} for \(Y\).

When asked how to keep cheese from sliding off a pizza, an LLM recommended adding \nicefrac{1}{8} cup of non-toxic Elmer's glue to the sauce~\citep{tan2024gluepizza}.\footnote{The suggestion traces back to a joke Reddit comment.} 
Such an output would receive a high \(\score{\Prob}{Y}{X}\) because it matches the premise's topic and the property of stickiness, even though the premise gives no reason to prefer glue over other ingredients.
The raw conditional probability \(\score{\Prob}{Y}{X}\) conflates the output's marginal probability \(\scorep{\Prob}{Y}\) with how much more likely the input \(X\) makes the output \(Y\).

Confirmation theory~\citep{confirmation2025crupi} defines a family of \emph{relevance functions}~\citep{fitelson1999plurality} that can capture the second dimension of argument strength.
In our work, we focus on the normalized \textbf{Bayes factor} \(\scorem{\Rel}{Y}{X}\) as a measure of relevance, also referred to as the Kemeny--Oppenheim measure~\citep{kemeny1952degree}:
\begin{equation}
    \label{eq:bf-generic}
    \scorem{\Rel}{Y}{X} =
    \frac{\score{\Prob}{X}{Y} - \score{\Prob}{X}{\neg Y}}
         {\score{\Prob}{X}{Y} + \score{\Prob}{X}{\neg Y}} \in [-1,1].
\end{equation}
The normalized Bayes factor in~\Cref{eq:bf-generic} is positive when the premise \(X\) is more probable under \(Y\) than under \(\neg Y\), negative when \(X\) is less probable under \(Y\), and zero when \(X\) is equally probable under both.
Unlike the difference \(\score{\Prob}{Y}{X} - \scorep{\Prob}{Y}\) and ratio \(\score{\Prob}{Y}{X}/\scorep{\Prob}{Y}\) measures, whose value under entailment varies with \(\scorep{\Prob}{Y}\), the normalized Bayes factor maps every entailment to \(+1\) (and every refutation to \(-1\)).

\begin{figure*}
\centering
  \includegraphics[width=\linewidth]{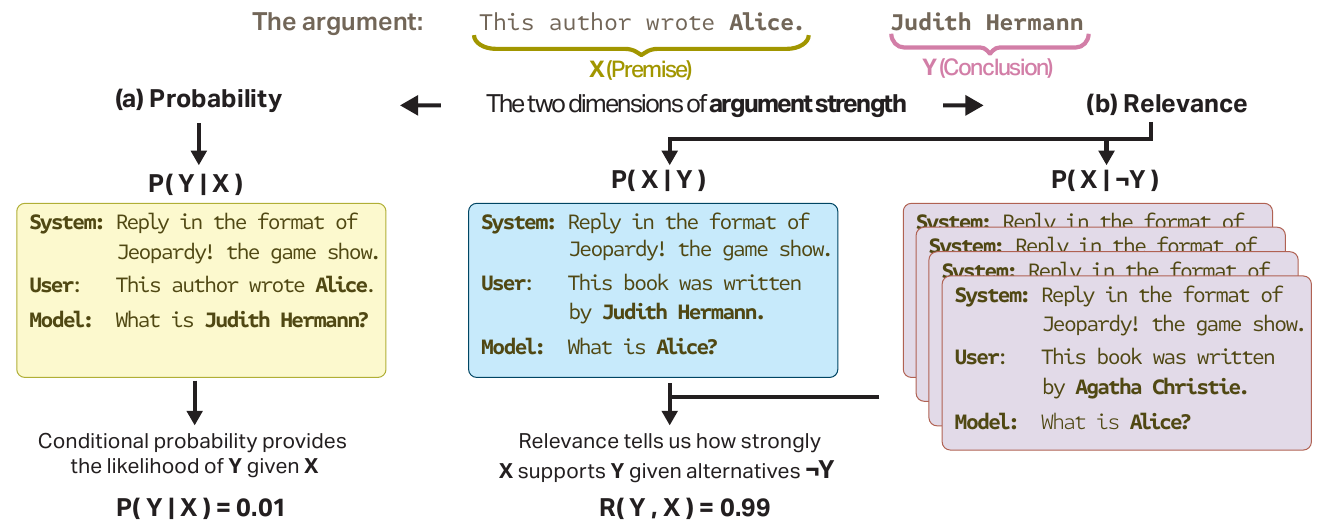}
    \caption{\textbf{Probability vs.\ relevance scores} (an illustrative example).
    We evaluate whether the premise \enquote{This author wrote \emph{Alice}} and the conclusion \enquote{Judith Hermann} form a sound argument. (\textbf{a}) The conditional probability \(\score{\Prob}{Y}{X}\) measures how probable the answer \(Y\) is given the premise \(X\), while (\textbf{b}) the relevance \(\scorem{\Rel}{Y}{X}\) measures how much more expected \(X\) is under \(Y\) than under sampled alternatives. \texttt{Llama-3.3-70B} gives this answer a low probability, suggesting that \emph{Judith Hermann} is an unlikely author of \emph{Alice}; the relevance score shows that the premise strongly supports the answer (Judith Hermann \emph{is} the author of \textit{Alice}). 
    A low probability can thus mask strong evidential support, which can lead to rejecting a sound argument.}
  \label{fig:flow}
\end{figure*}

\paragraph{Probability vs.\ relevance in LLMs.}
A strong argument requires both high probability and positive relevance, yet LLM decoding attends only to the probability dimension of strength. 
Under greedy decoding, LLMs pick the outputs based on the highest next-token probability value:
\begin{equation}
    \label{eq:greedy-decoding}
    \arg\max_{y_t \in \mathcal{V}} \score{\Prob}{y_t}{y_{<t}, X}.
\end{equation}
This does not account for the \textit{relevance} of \(X\) to \(Y\).
In principle, then, probability is an incomplete measure of argument strength.
In practice, this may not be the case: an LLM trained on enough data could assign high probability mainly to outputs that its input supports, so that \(\score{\Prob}{Y}{X}\) already reflects relevance.
Whether LLMs need relevance as a separate signal or whether probability suffices is therefore an empirical question.  

\begin{tcolorbox}[blanker, left=10pt, borderline west={3pt}{0pt}{gray!50}]
    One final note regarding terminology.
    We use \emph{completion argument} for the argument whose premise is an LLM's input and whose conclusion is its completion. \\[4pt]
    Further, we will call a \emph{completion argument} $X \therefore Y$ \textbf{sound} iff the claim it expresses is true.
    For instance, let $X$ be the input string \enquote{The capital of France is}; and, let $Y$ be the output string \enquote{Paris.}  The corresponding completion argument $X \therefore Y$ is sound. \\[4pt]
    On the other hand, if $Y\boldsymbol{'}$ is the output string \enquote{Berlin,} then the corresponding completion argument $X \therefore Y\boldsymbol{'}$ is \textbf{unsound}. 
    In~\Cref{tab:notation,tab:notation-trends}, we provide a summary of notations.
\end{tcolorbox}
Ideally, we would like our models to be reliable at separating the \textit{sound} from the \textit{unsound} completion arguments.
After all, what we are ultimately interested in is not merely the strength of the completion argument from \(X\) to \(Y\) (\textit{i.e.}, how probable $Y$ is given $X$ and how relevant $X$ is to $Y$).
We want to know \textit{whether the completed sentence formed by the LLM is true}.

\subsection*{Related work}
Earlier work has examined methods to discount \(\scorep{\Prob}{Y}\).
\citet{zhao2021before} and \citet{holtzman2021pmi} divide \(\score{\Prob}{Y}{X}\) by a proxy for the prior \(\scorep{\Prob}{Y}\), obtained from a content-free input or a domain-level prompt.
Subsequent work refines these estimates with in-domain words \citep{fei2023mitigating} and input-dependent priors \citep{tan2025surprise}, and extends them to multi-token labels \citep{sanzguerrero2025mitigating}, while \citet{min2022noisy} use the reverse conditional \(\score{\Prob}{X}{Y}\)~\citep[see][for a survey]{geng2024survey}. 

In confirmation-theoretic terms, these methods move \(\score{\Prob}{Y}{X}\) from probability toward relevance \citep{fitelson1999plurality}. 
However, each work folds relevance into a single score to choose among potential outputs \(Y\) for a given input \(X\).
We instead keep probability \(\Prob\) and relevance \(\Rel\) as separate dimensions, compare the two across arguments rather than among candidate outputs, and track how the relationship between the two scores changes as LLMs scale.

\subsection*{Contributions}
Our experiments are based on 27 LLMs from six families spanning \(135\) million to \(72\) billion parameters on \texttt{PopQA}~\citep{mallen2023trust-popqa}.
\begin{enumerate}[leftmargin=10pt,itemsep=1pt]
    \item \textbf{A relevance score for LLMs.}
    We adapt the normalized Bayes factor relevance measure to LLM scoring and propose a negative-sampling scheme to estimate its \(\neg Y\) term.
    \item \textbf{Relevance as a signal of soundness.}
    The relevance score $\scorem{\Rel}{Y}{X}$ separates sound and unsound arguments better than $\score{\Prob}{Y}{X}$ in $26$ of $27$ LLMs.
    The margin is largest in small LLMs ($\mathrm{AP}_{\Rel}=0.78$ vs.\ $\mathrm{AP}_{\Prob} = 0.67$) and narrows toward zero at scale.
    \item \textbf{Relevance as a complement to probability.}
    Adding \(\Rel\) to \(\Prob\) improves average precision across every LLM.
    On average, the inclusion of the relevance score closes over a third of the gap between $\Prob$'s average precision and a perfect score ($38$\% on average), with no detectable trend with size.  
    Across individual LLMs, this share ranges from $22$\% to $52$\% and varies mainly by family.
    \item \textbf{Partial absorption.} As LLMs scale, $\Prob$ carries a growing share of what $\Rel$ explains about the labels of arguments.
    The absorption ratio rises from $0.23$ to $0.50$ across LLM sizes, while the part unique to $\Rel$ shows no detectable decline.
\end{enumerate}

\section{Background}
\label{sec:background}

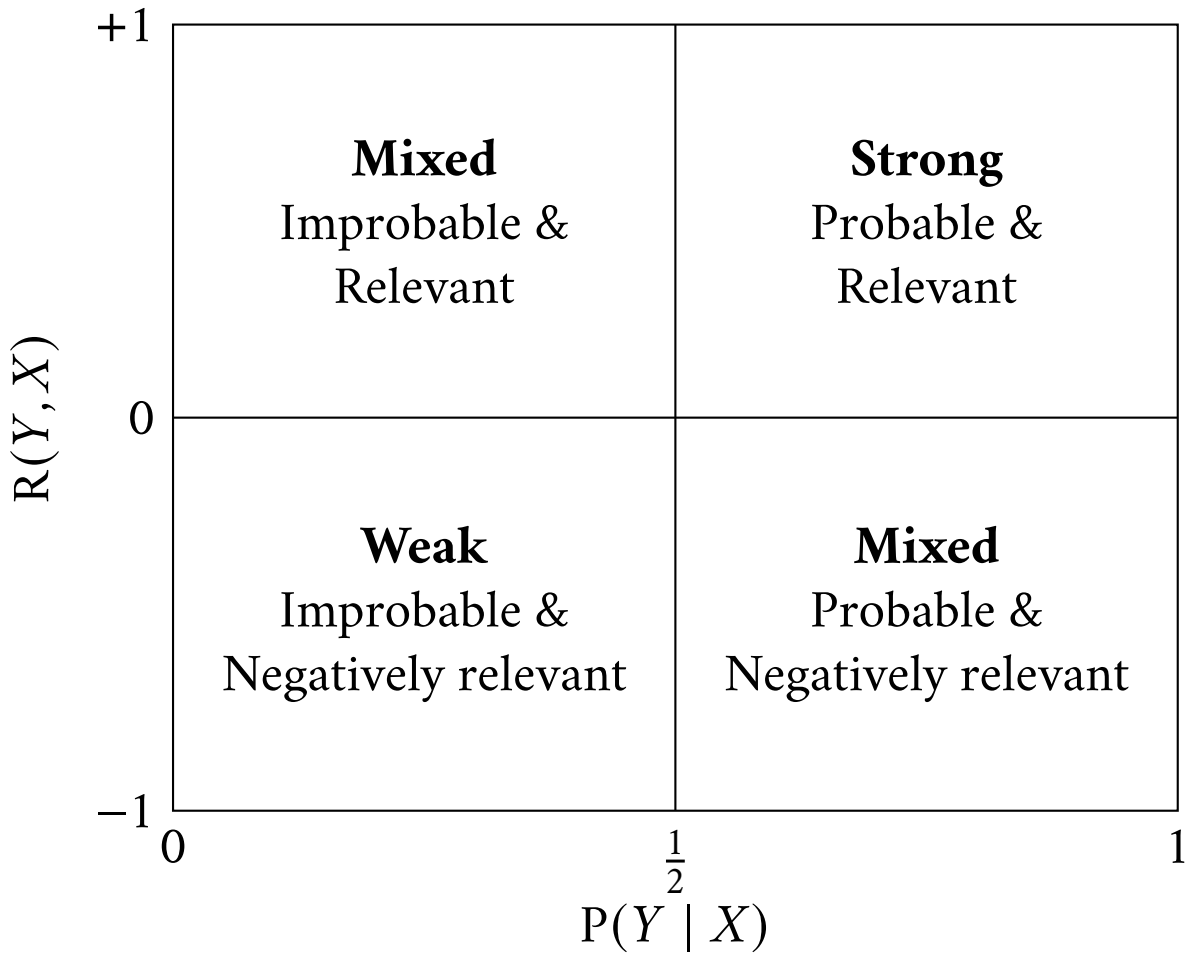
\begin{figure}[ht]
\centering
\begin{tikzpicture}[x=0.78\columnwidth, y=2.6cm]
  \draw (0,-1) rectangle (1,1);
  \draw (0.5,-1) -- (0.5,1);   
  \draw (0,0) -- (1,0);        

  \foreach \x/\l in {0/0,0.5/\tfrac12,1/1} \node[below] at (\x,-1) {$\l$};
  \foreach \y/\l in {-1/-1,0/0,1/+1} \node[left] at (0,\y) {$\l$};
  \node[below=14pt] at (0.5,-1) {$\score{\Prob}{Y}{X}$};
  \node[rotate=90,above=18pt] at (0,0) {$\scorem{\Rel}{Y}{X}$};

  \node[align=center] at (0.75, 0.5) {\textbf{Strong}\\Probable \&\\Relevant};
  \node[align=center] at (0.25, 0.5) {\textbf{Mixed}\\Improbable \&\\Relevant};
  \node[align=center] at (0.25,-0.5) {\textbf{Weak}\\Improbable \&\\Negatively relevant};
  \node[align=center] at (0.75,-0.5) {\textbf{Mixed}\\Probable \&\\Negatively relevant};
\end{tikzpicture}
\caption{Two-dimensional argument strength map~\citep{fitelson2026twodim}.
Strength and soundness are distinct: a sound argument can receive scores
outside the \textbf{strong} quadrant (\Cref{fig:flow}).}
\label{fig:quadrants}
\end{figure}

Following \citet{fitelson2026twodim}, we assess an argument \(X\therefore Y\) along two dimensions: its probability \(\score{\Prob}{Y}{X}\), and its relevance \(\scorem{\Rel}{Y}{X}\), which measures how strongly \(X\) favors \(Y\) over its negation. 
Both coordinates are evaluated using the same probability distribution. 
They are independently variable in the following precise sense: every pair in \((0,1)\times(-1,1)\) is realizable by some argument \(X \therefore Y\) and probability distribution. 
Accordingly, \Cref{fig:quadrants} distinguishes four profiles: probable and positively relevant, improbable and negatively relevant, and two mixed profiles, in which an argument is probable but negatively relevant or improbable but positively relevant. 
The glue-pizza example is intended to illustrate the first mixed profile (probable but not positively relevant), while the answer in~\Cref{fig:flow} illustrates the second.

The argument's strength is irreducibly two-dimensional.
No continuous single-number score that increases with relevance can consistently rank strong arguments above improbable ones~\citep{fitelson2026twodim}.
And for LLMs, greedy decoding (\Cref{eq:greedy-decoding}) commits to one coordinate and discards the other.

\subsection{Simulations with probability and relevance}
\label{sec:simulations}

Although probability and relevance are logically independent, they are not necessarily statistically independent: across a set of arguments, \(\score{\Prob}{Y}{X}\) and \(\scorem{\Rel}{Y}{X}\) can covary.
We derive their joint behavior analytically under a uniform prior over joint distributions and confirm it with synthetic experiments.

Consider an argument \(X \therefore Y\).  
The joint distribution of \(X\) and \(Y\) is determined by the probabilities of the four \emph{state descriptions}~\citep{carnap1962logical}: \(X \wedge Y\), \(X \wedge \neg Y\), \(\neg X \wedge Y\), and \(\neg X \wedge \neg Y\).
Each corresponds to one of the four possible truth-value assignments to \(X\) and \(Y\); they are mutually exclusive and jointly exhaustive.
We write these probabilities as \((a_1, a_2, a_3, a_4)\), respectively, with \(a_i \ge 0\) and \(\sum_i a_i = 1\), so each such distribution is a point in the 3-simplex.
In our synthetic experiments, we draw these probabilities uniformly from the simplex, \((a_1,\dots,a_4) \sim \mathrm{Dirichlet}(1,1,1,1)\).

We reparametrize the joint distribution of \(X\) and \(Y\) by the prior probability of the conclusion and the probability of the premise under \(Y\) and \(\neg Y\):
\begin{equation}
  t = \scorep{\Prob}{Y}, \quad u = \score{\Prob}{X}{Y}, \quad v = \score{\Prob}{X}{\neg Y},
\end{equation}
so that we have \(a_1 = tu\), \(a_2 = (1-t)v\), \(a_3 = t(1-u)\), and \(a_4 = (1-t)(1-v)\).
Every joint distribution of \(X\) and \(Y\) (with all \(a_i > 0\)) corresponds to exactly one tuple \((t,u,v) \in (0,1)^3\). Sampling the state probabilities uniformly is equivalent to sampling these three quantities independently with \(t \sim \mathrm{Beta}(2,2)\) and \(u, v \overset{\text{iid}}{\sim} \mathcal{U}(0,1)\).
Intuitively, \(t = a_1 + a_3\) is the sum of two state probabilities and so concentrates toward \(\nicefrac12\), whereas \(u\) and \(v\) only determine how the probability of \(Y\) and of \(\neg Y\), respectively, splits between \(X\) and \(\neg X\), and so remain uniform.

The two coordinates of argument strength are
\begin{equation}
  \score{\Prob}{Y}{X} = \frac{tu}{tu + (1-t)v} \qquad
  \scorem{\Rel}{Y}{X} = \frac{u-v}{u+v}.
\end{equation}
Both coordinates depend on the likelihoods only through the inverse likelihood ratio \(\lambda = v/u\):
\begin{equation}
\label{eq:lambda-form}
  \score{\Prob}{Y}{X} = \frac{t}{t + (1-t)\lambda} \qquad
  \scorem{\Rel}{Y}{X} = \frac{1-\lambda}{1+\lambda}.
\end{equation}
Relevance is thus a function of \(\lambda\) alone and, under this prior, independent of \(t\), whereas probability mixes \(\lambda\) with the prior
\(t\). 

\paragraph{Strong quadrant: exact results.}
We first consider the \emph{strong quadrant}, \(\score{\Prob}{Y}{X} > \nicefrac12\) and \(\scorem{\Rel}{Y}{X} > 0\), where both coordinates endorse \(Y\) and the correlation has a closed form.
Positive relevance is equivalent to \(\lambda < 1\), and \(\score{\Prob}{Y}{X} > \nicefrac12\) to \(t > \lambda/(1+\lambda)\).
Substituting \(v = \lambda u\) (\(dv = u\,d\lambda\)) and integrating out \(u\) gives density \(3t(1-t)\) over \((t,\lambda)\) on this region, which has probability \(\int_0^1\!\int_{\lambda/(1+\lambda)}^1 3t(1-t)\,dt\,d\lambda = \nicefrac38\). The Pearson correlation and least-squares line, with relevance as the dependent variable, are
\begin{equation}
\begin{split}
      \operatorname{corr}\bigl(\score{\Prob}{Y}{X}, \scorem{\Rel}{Y}{X}\bigr)
  = \frac{2(27\pi^2-263)}{13} \approx 0.535,\\
  \widehat{\scorem{\Rel}{Y}{X}} \approx -0.388 + 1.071\,\score{\Prob}{Y}{X}.
\end{split}
\end{equation}

\paragraph{Strong quadrant: simulation.}
We confirm these values with \(10^7\) draws from \(\mathrm{Dirichlet}(1,1,1,1)\). 
Of these, \(3{,}750{,}436\) fall in the strong quadrant, or \(37.5\%\), matching \(\nicefrac38\).
This gives a sample Pearson correlation \(r \approx 0.535\) and a fitted line 
\[\widehat{\scorem{\Rel}{Y}{X}} \approx -0.388 + 1.070\,\score{\Prob}{Y}{X},
\]
and Spearman rank correlation \(\rho \approx 0.536\).

\begin{table}[ht]
\centering
\renewcommand{\arraystretch}{1.2}
\begin{tabular}{lccc}
\toprule
Region & Mass & Pearson \(r\) & Spearman \(\rho\) \\
\midrule
All arguments & \(1\) & \(0.73\) & \(0.72\) \\
Strong (\(\Prob>\nicefrac12,\ \Rel>0\)) & \(\nicefrac38\) & \(0.535\) & \(0.536\) \\
\bottomrule
\end{tabular}
    \caption{\textbf{Correlation between probability \(\score{\Prob}{Y}{X}\) and relevance \(\scorem{\Rel}{Y}{X}\) for a coherent reasoner} (under a uniform prior over the simplex). 
    Masses and the strong-quadrant Pearson \(r\) are exact; other entries are Monte Carlo estimates (\(10^7\) draws; Monte Carlo standard error \(<0.001\)). }
\label{tab:coherent-benchmark}
\end{table}

\paragraph{Implications.}
Every simulated argument is scored with probabilities derived from a single joint distribution over \(X\) and \(Y\), so these values describe a \emph{coherent} reasoner.
Even for such a reasoner, probability does not determine relevance.
Per \Cref{eq:lambda-form}, relevance depends only on the inverse likelihood ratio \(\lambda\), whereas probability also depends on the prior \(t = \scorep{\Prob}{Y}\). 
Two arguments with the same probability can therefore differ in relevance whenever their priors differ.

Under the uniform prior (which we use as a reference point), $\Prob$ and $\Rel$ are only partially associated: over all arguments their rank correlation is \(\rho \approx 0.72\) (\Cref{tab:coherent-benchmark}), and among strong arguments \(\score{\Prob}{Y}{X}\) linearly explains only \(r^2 \approx 29\%\) of the variance in \(\scorem{\Rel}{Y}{X}\). 
\emph{A gap between probability and relevance is thus expected even from a coherent reasoner, and access to \(\Rel\) provides additional information about the argument's strength.}
\section{Methods and Setup}
\label{sec:methods}

\paragraph{Conditional sequence scoring.}
The \emph{chain-rule score} in \Cref{eq:cond-prob}, the product of next-token probabilities, estimates how likely a continuation \(Y\) is given the input \(X\), but it decreases monotonically with the length \(|Y|\), and does not allow reliable comparison of sequences with different lengths.
We therefore adopt the length-normalized, \emph{per-token} probability score, equivalent to the inverse perplexity~\citep{jm3}, and defined as:
\begin{equation}
\label{eq:ptp}
    \score{\Prob}{Y}{X}
    := \left( \prod_{t=1}^{T} \score{\Prob}{y_t}{y_{<t},\, X} \right)^{\!1/T},
\end{equation}
where \(y_t \in \mathcal{V}\) is the \(t\)-th token of \(Y\) and \(T = |Y|\). 
Like the chain-rule score in \Cref{eq:cond-prob}, \(\Prob\) lies in \([0,1]\), but is less sensitive to \(T\). 
From here on, \(\score{\Prob}{Y}{X}\) denotes this per-token score, which we call the \emph{probability score}.
To compute the relevance score \(\scorem{\Rel}{Y}{X}\), we use this definition of \(\Prob\) in~\Cref{eq:bf-generic}.

\paragraph{Negative sampling.}
We estimate \(\score{\Prob}{X}{\neg Y}\) by averaging over a set \(\mathcal S\) of alternative conclusions \(\widetilde Y \neq Y\), drawn uniformly from the objects of the same relation (e.g., other cities if $Y$ is a city):
\begin{equation}
\label{eq:neg-sampling}
    \score{\NProb}{X}{ \neg Y}
    := \frac{1}{|\mathcal{S}|}
        \sum_{\widetilde{Y}\in\mathcal{S}} \score{\Prob}{X}{\widetilde{Y}} \text{, where } \widetilde{Y}\neq Y .
\end{equation}

This weights all alternatives equally, i.e., it assumes a uniform prior over \(\mathcal S\). 
Substituting~\Cref{eq:ptp,eq:neg-sampling} into the normalized Bayes factor (\Cref{eq:bf-generic}) gives
\begin{equation}
\label{eq:R-ptp}
    \scorem{\Rel}{Y}{X}
    = \frac{\score{\Prob}{X}{Y} - \score{\NProb}{X}{\neg Y}}
           {\score{\Prob}{X}{Y} + \score{\NProb}{X}{\neg Y}} .
\end{equation}

\subsection{Setup}
\label{sec:setup}

\paragraph{Data.}
We derive \emph{completion arguments} \( X \therefore Y \) from \texttt{PopQA}~\citep{mallen2023trust-popqa}. 
It contains relation triplets $(s, \vec r, o)$ spanning $16$ relations (e.g., capital of, or occupation). 
In~\Cref{tab:data-rel,tab:templates}, we provide a full overview.

We subsample \texttt{PopQA} to $1{,}710$ triplets.
For each sampled triplet, we build one \emph{swapped triplet} by holding the relation \(\vec r_i\) and the object \(o_i\) fixed and replacing the subject with a different subject \(s' \neq s\) (drawn from the same relation).
For example, the \texttt{PopQA} triplet (\emph{France}, \texttt{capital}, \emph{Paris}) gives the swapped triplet (\emph{Germany}, \texttt{capital}, \emph{Paris}).
The final dataset has $3{,}420$ triplets, balanced $1{:}1$ within every relation. 

\begin{tcolorbox}[blanker, left=10pt, borderline west={3pt}{0pt}{gray!50}]
    As in~\Cref{sec:intro}, a completion argument \(X \therefore Y\) is \emph{sound} iff the completed text is true.
    We label soundness based on \texttt{PopQA}: each \texttt{PopQA} triplet yields one \emph{sound} argument, and each swapped triplet yields one \emph{unsound} argument, provided \texttt{PopQA} does not list its object, or any of the object’s aliases, as an answer for the swapped subject~(\Cref{app:data}).
\end{tcolorbox}

\paragraph{Prompts.}
We score each argument via a \emph{Jeopardy!}-style prompt.
For the \texttt{capital} relation, whose subject \(s\) is a country and whose object \(o\) is a city, we estimate \(\score{\Prob}{Y}{X}\) via:
\begin{tcolorbox}[blanker, left=10pt, borderline west={3pt}{0pt}{gray!50}]
    \textbf{System:} Reply in the format of \emph{Jeopardy!} the game show. The user provides a statement, and you respond with a question that fits it, in the form \enquote{What is \(\langle\text{term}\rangle\)}.\\[2pt]
    \textbf{User:} This \underline{city is the capital of} $\langle X \rangle$. \\[2pt]
    \textbf{Model:} What is $\langle Y \rangle$?
\end{tcolorbox}
The underlined part of the user message depends on which direction we are estimating, \(\score{\Prob}{Y}{X}\) or \(\score{\Prob}{X}{Y}\); 
\(T\) in~\Cref{eq:ptp} corresponds to the length of tokenized \(Y\) (or \(X\) in the reverse direction).
We list templates for all 16 relations in~\Cref{tab:templates}.
In~\Cref{app:data}, we also describe how we sample the alternatives used by \(\Rel\).

\paragraph{Data splits and uncertainty.}
We split the $3{,}420$ arguments into a training set ($1{,}886$) and a held-out set ($1{,}534$).
All logistic regressions are fit on the training set;
all reported metrics ($\mathrm{AP}$, $\Delta\mathrm{AP}_{\Rel}$, $\text{Rel-AP}_{\Rel}$, $\rho$, and the commonality components) are computed on the held-out set.

Confidence intervals come from a cluster bootstrap with $1{,}000$ resamples.
We resample, with replacement, clusters of held-out arguments that share a relation and an object (e.g., \textit{capital}, \textit{Paris}).
A sound argument and its unsound counterpart differ only in the subject and are therefore not independent; resampling single arguments would make the intervals too narrow.

Confidence intervals for differences (e.g., $\mathrm{AP}_{\Rel} - \mathrm{AP}_{\Prob}$) are \emph{paired}: both quantities are computed on the same resampled arguments in each draw, and the difference is taken within the draw (resample indices are shared across LLMs).

\paragraph{Selection of large language models.} 
Our evaluation includes 27 open-weight large language models.
These cover six LLM families, with the parameter count ranging from $135$ million to $72$ billion. 
We provide a full list of LLMs in~\Cref{tab:models}.
Following \citet{kaplan2020scaling}, we focus on the language-only parameter count \(N\).
However, in the last part of the analysis, we consider attributes such as vocabulary size, number of decoder layers, and residual-stream width. 
We provide an overview of these attributes in~\Cref{tab:model-detailed}.

\subsection{Evaluation}
We evaluate two aspects of the \(\Prob\) and \(\Rel\) scores: performance and absorption.

\paragraph{Average precision.}
We measure the performance of each scoring method via the average precision ($\mathrm{AP}$).
It reflects how well a scoring method ranks sound arguments above unsound ones: the area under the precision--recall curve (\Cref{eq:ap}).
For thresholds \(\epsilon\), we classify an argument as \textit{sound} when its score is at least \(\epsilon\). 
Based on this threshold, we count true positives ($\mathrm{TP}$), false negatives ($\mathrm{FN}$), and false positives ($\mathrm{FP}$).
Given $N_{\epsilon}$ thresholds, we compute precision $\operatorname{Prec}(\epsilon)$  and recall $\operatorname{Rec}(\epsilon)$ at each threshold $\epsilon$ (thresholds are ordered such that recall increases)
\begin{equation}
    \label{eq:performance}
    \operatorname{Prec}(\epsilon) =
    \frac{\mathrm{TP}_{\epsilon}}{\mathrm{TP}_{\epsilon} + \mathrm{FP}_{\epsilon}},\quad
    \operatorname{Rec}(\epsilon) =
    \frac{\mathrm{TP}_{\epsilon}}{\mathrm{TP}_{\epsilon} + \mathrm{FN}_{\epsilon}}.
\end{equation}
The average precision is then computed as
\begin{equation}
    \label{eq:ap}
    \mathrm{AP} = \sum_{k=1}^{N_{\epsilon}}
    \bigl(\operatorname{Rec}(\epsilon_k) - \operatorname{Rec}(\epsilon_{k-1})\bigr)\,
    \operatorname{Prec}(\epsilon_k).
\end{equation}
A high AP means that sound arguments are ranked above unsound ones more consistently.
For a single scoring method, AP depends entirely on the ranking of samples, so we compute $\mathrm{AP}_{\Prob}$ and $\mathrm{AP}_{\Rel}$ directly from the raw scores without fitting any regression models. 

\paragraph{Joint use of scores.}
To measure what the two scoring methods achieve \emph{jointly}, we fit a logistic regression that uses \emph{both} scores to predict the label \(c \in \{0,1\}\):
\begin{equation}
  \label{eq:logreg}
  \hat{\pi} = \sigma\bigl(w_0 + w_{\Prob}\score{\Prob}{Y}{X}+ w_{\Rel}\scorem{\Rel}{Y}{X}\bigr),
\end{equation}
where \(\hat{\pi}\) is the predicted probability provided by the logistic regression and \(\sigma\) is the sigmoid function.
We fit the regression on the training split and compute \(\mathrm{AP}_{\Prob+\Rel}\) from \(\hat{\pi}\) on the held-out split.
It allows us to compute the raw gain in \(\mathrm{AP}\) provided by relevance scores:
\begin{equation}
    \label{eq:ap-gain}
    \Delta \mathrm{AP}_{\Rel} = \mathrm{AP}_{\Prob+\Rel} - \mathrm{AP}_{\Prob} 
\end{equation}
\(\Delta \mathrm{AP}_{\Rel}\) is analogous to the leave-one-covariate-out feature importance measure~\citep{williamson2020}. 
In our case, it quantifies the drop in average precision when \(\Rel\) is removed from the joint regression. 

\paragraph{Relative average precision.}
Raw $\mathrm{AP}$ gains in \Cref{eq:ap-gain} are difficult to compare across LLMs since larger LLMs leave less room for improvement.
We therefore measure the share of the remaining headroom that relevance closes, or relative average precision:
\begin{equation}
  \label{eq:rel-ap}
  \mathrm{Rel\text{-}AP}_{\Rel}
  = \frac{\mathrm{AP}_{\Prob+\Rel} - \mathrm{AP}_{\Prob}}{1 - \mathrm{AP}_{\Prob}}   = \frac{\Delta \mathrm{AP}_{\Rel}}{1 - \mathrm{AP}_{\Prob}}.
\end{equation}
\(\mathrm{Rel\text{-}AP}_{\Rel} = 0\) means relevance adds nothing to the performance beyond what the probability score provides.
\(\mathrm{Rel\text{-}AP}_{\Rel} = 1\) means it closes the entire performance gap left by the probability score.

\begin{figure*}[t]
\centering
\begin{subfigure}{\linewidth}
  \centering
\includegraphics[width=\linewidth]{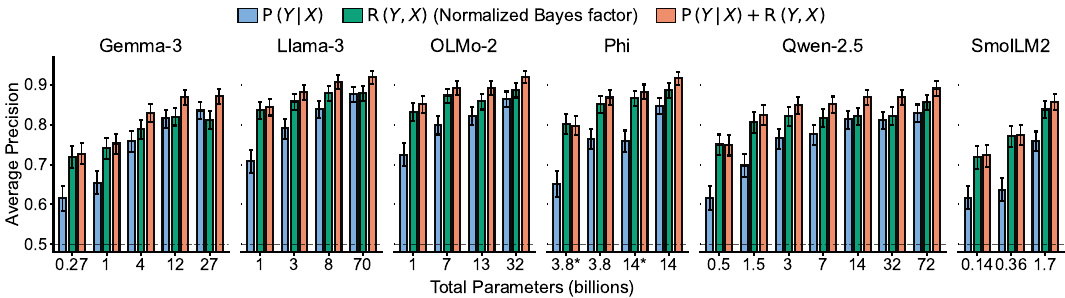}
\phantomcaption\label{fig:performance-ap}
\end{subfigure}
\\[-2ex]
\begin{subfigure}{\linewidth}
  \centering
  \includegraphics[width=\linewidth]{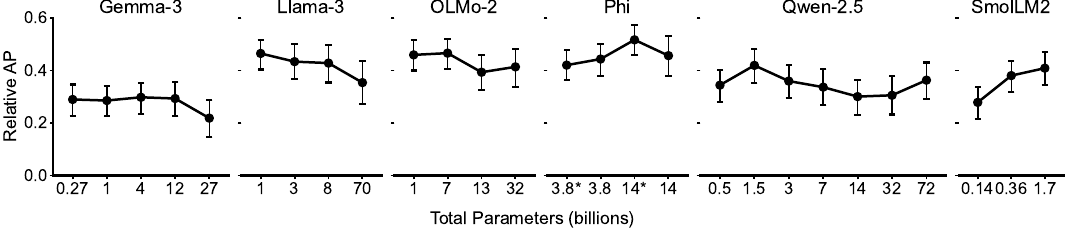}
  \phantomcaption\label{fig:performance-rel-ap}
\end{subfigure}
\caption{\textbf{Performance of scoring methods} across 27 LLMs (six families).
\textbf{(top)} Average precision of the probability score \(\score{\Prob}{Y}{X}\), the relevance score \(\scorem{\Rel}{Y}{X}\), and their joint fit (a logistic regression on \(\Prob + \Rel\)).
Error bars are 95\% cluster-bootstrap confidence intervals. 
The dashed line is a chance $\mathrm{AP}\approx0.5$. 
$\Rel$ has the higher AP in 26 of 27 LLMs, and combining the two scores improves $\mathrm{AP}$ over \(\Prob\) alone in every LLM.
\textbf{(bottom)} Relative \(\mathrm{AP}_{\Rel}\), in \Cref{eq:rel-ap}, ranges from \(0.22\) to \(0.52\), and shows no detectable language-only size trend ($-0.011$ $[-0.037, +0.014]$ per decade).
Full overview in~\Cref{tab:ap-by-model,tab:trends}. \texttt{Phi} models with $*$ mark \texttt{Phi-3/3.5} versions.}
  \label{fig:performance}
\end{figure*}

\subsection{Overlap and absorption}
\label{sec:setup-overlap}

Average precision lets us compare the performance of the scoring methods, but it does not tell us whether the two scores explain the same part of the soundness label (i.e., whether an argument is sound). 
We say that $\score{\Prob}{Y}{X}$ \emph{absorbs} $\scorem{\Rel}{Y}{X}$ to the extent that what $\Rel$ explains about the label is also explained by $\Prob$.
Full absorption would make $\Rel$ redundant given $\Prob$.

We measure overlap in two ways.
The first ignores the ground-truth labels and asks whether the two scores order arguments alike (rank correlation).
The second asks whether the two scores explain the \emph{same part} of the label (commonality analysis).
We then evaluate how both change as the LLMs grow in the number of language-only parameters \(N\).

\paragraph{Rank correlation.} 
We first measure how well $\score{\Prob}{Y}{X}$ and $\scorem{\Rel}{Y}{X}$ agree on the ordering of arguments.
Spearman rank correlation $\rho$ captures agreement in \emph{ordering} rather than magnitude. If $\score{\Prob}{Y}{X}$ increasingly encodes the strength of evidence carried by $\scorem{\Rel}{Y}{X}$, the two orderings should coincide more, so $\rho$ should rise with the LLM scale.

\paragraph{Commonality analysis.}
Commonality analysis further partitions the variance explained by the two scoring methods into a component unique to each and a component common to both~\citep{nimon2013variance}. 

We fit three logistic regressions of the binary label: on the probability score alone, the relevance score alone, and both together. 
We compute \citeauthor{efron1978reg}'s pseudo-$\mathcal{R}^2$, denoted $\mathcal{R}^2_{\Prob}$, $\mathcal{R}^2_R$, and $\mathcal{R}^2_{\Prob+\Rel}$ (each is fit on a training split and is scored on a held-out split). 
The unique components are
\begin{equation}
\label{eq:commonality-analysis}
    \underbrace{U_{\Prob} = \mathcal{R}^2_{\Prob+\Rel}-\mathcal{R}^2_{\Rel}}_{\text{unique to }\score{\Prob}{Y}{X}},\quad
\underbrace{U_{\Rel} = \mathcal{R}^2_{\Prob+\Rel}-\mathcal{R}^2_{\Prob}}_{\text{unique to }\scorem{\Rel}{Y}{X}},
\end{equation}
with the common component defined as
\begin{equation}
\label{eq:commonality-analysis-common}
  C = \mathcal{R}^2_{\Prob}+\mathcal{R}^2_{\Rel}-\mathcal{R}^2_{\Prob+\Rel}.
\end{equation}
Together, expressions in~\Cref{eq:commonality-analysis,eq:commonality-analysis-common} summarize the jointly explained variance $U_{\Prob}+U_{\Rel}+C = \mathcal{R}^2_{\Prob+\Rel}$. The common component $C$ is the part of the label that either score could account for on its own. $U_{\Rel}$ is what the relevance score explains beyond the probability score. 

The commonality component $C$ alone does not distinguish absorption from improvement: it is bounded by how much the relevance score explains, $\mathcal{R}^2_{\Rel}=C+U_{\Rel}$, which itself grows with the LLM scale (same issue as with the raw gain in average precision).
We therefore normalize $C$ by $\Rel$'s own explanatory power, which gives the absorption ratio (\(A_{\Rel}\)):
\begin{equation}
    \label{eq:absorption-rate}
    A_{\Rel} = \frac{C}{C + U_{\Rel}}=\frac{C}{\mathcal{R}^2_{\Rel}}
\end{equation}
the fraction of what $\Rel$ explains about the label that $\Prob$ also explains.
$A_{\Rel}=0$ means $\Prob$ carries none of $\Rel$'s information, and $A_{\Rel}=1$ means full absorption: $\Rel$ adds nothing beyond $\Prob$.

\paragraph{Trend estimation.} We regress each performance and absorption quantity on the language-only parameter count $\log_{10} N$ and report the slope per \textit{decade} (a tenfold increase in $N$).
To do so, we use a three-level random-effects meta-regression~\citep{konstantopoulos2011three}. 
The three levels are each quantity's sampling error (with its squared bootstrap standard error as known variance), residual heterogeneity between LLMs within a family, and a random intercept for each family.
We fit by REML~\citep{patterson1971reml} via \texttt{metafor} \citep{viechtbauer2010metafor} and test slopes with $t$-tests on containment degrees of freedom ($\text{df} = 25$).

For each fit, we report two residual standard deviations that summarize how far LLMs lie from the trend line beyond sampling error: $\hat\tau_\text{fam}$ between families and $\hat\tau_\text{LLM}$ between LLMs within a family. 
A larger $\hat\tau_\text{fam}$ means that family identity predicts whether an LLM lies above or below the trend line; a larger $\hat\tau_\text{LLM}$ means that LLMs scatter more around their family's trend line.

Additionally, we report a \emph{family share}, \(\hat\tau^2_\text{fam}/(\hat\tau^2_\text{fam}+\hat\tau^2_\text{LLM})\), the fraction of the heterogeneity that is due to the differences between families. A higher value means that family identity matters beyond size. $I^2$ is the fraction of the variation around the trend that is heterogeneity rather than sampling error; a higher value means the deviations go beyond sampling error, so LLM attributes besides the size \(N\) \emph{may} explain them (\Cref{app:meta-regression}).

\paragraph{LLM attributes beyond scale.}
LLMs of similar scale still differ in architecture. 
Thus, we test whether two attributes explain the absorption ratio $A_{\Rel}$ beyond the language-only parameter count $N$:
\begin{itemize}[itemsep=1pt,topsep=1pt]
    \item \textbf{Vocabulary size}, $\log_{10}|\mathcal{V}|$: the log-scaled number of tokens in the LLM's vocabulary \citep{tao2024scaling};
    \item \textbf{Aspect ratio}, $\log_{10} (d_\text{model}/n_\text{layer})$: residual-stream width divided by the number of decoder layers (log-scaled). It separates deep/narrow LLMs from shallow/wide ones of equal size~\citep{kaplan2020scaling}.
\end{itemize}
Each attribute $z$ is standardized and added to the regression model, $A_{\Rel} \sim \log_{10} N + z$, with the same random intercepts for family and for LLM within family. 

We test the coefficient of $z$ in two ways. The standard $t$-test (based on the meta-regression) assumes family and LLM effects are normally distributed and fully capture the relation between LLMs within a family.
However, vocabulary size is nearly identical within every family except \texttt{Phi-3/4}~(see~\Cref{tab:model-detailed}); so the effect of \(|\mathcal{V}|\) rests mostly on six family-level contrasts.
In this case, the standard test can be overconfident.

We therefore also report a $p_\text{CR2}\text{-value}$, based on cluster-robust (CR2) standard errors with Satterthwaite degrees of freedom~\citep{pustejovsky2018small}. 
CR2 treats each family, rather than each LLM, as one independent observation. It makes no assumption about how LLMs within a family are related and is designed for few clusters.
We provide additional results on the trend estimation in~\Cref{app:meta-regression}.

\begin{figure*}[th]
\centering
\includegraphics[width=\linewidth]{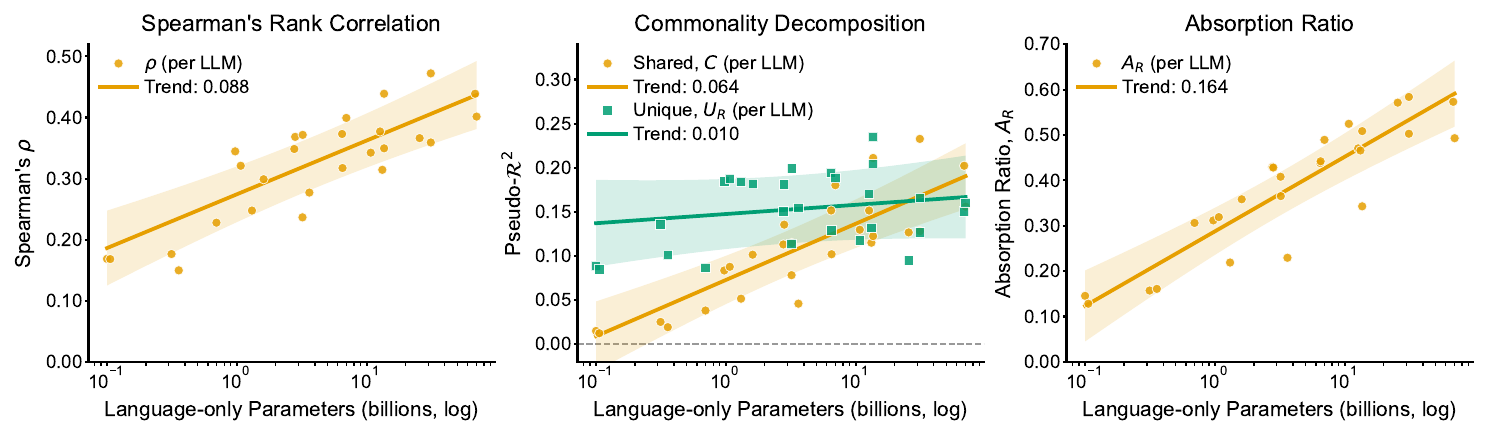}
    \caption{\textbf{Overlap and absorption across LLM sizes.}
\textbf{(Left)}
Spearman rank agreement between $\Prob$ and $\Rel$, rising from a mean of $0.23$ in the smallest LLMs to $0.39$ in the largest (see~\Cref{tab:overview-by-tercile}).
\textbf{(Middle)} Commonality decomposition of \citeauthor{efron1978reg}'s pseudo-$\mathcal{R}^2$.
The shared component $C$ grows with scale: $\Prob$ carries more of what $\Rel$ explains, while the component unique to $\Rel$, $U_{\Rel}$, stays positive with no detectable trend.
\textbf{(Right)} Absorption ratio $A_{\Rel}$: the fraction of what $\scorem{\Rel}{Y}{X}$ explains about the \textit{sound}/\textit{unsound} label that $\score{\Prob}{Y}{X}$ also explains. 
It rises from a mean of $0.23$ in the smallest LLMs to $0.50$ in the largest LLMs (see~\Cref{tab:overview-by-tercile}) but stays below full absorption ($A_{\Rel}=1$) in every LLM.
Together, the panels show that the probability score absorbs part of the relevance dimension as LLMs scale, while the part unique to relevance shows no detectable decline. 
Trends are random-effects meta-regressions on $\log_{10} N$, language-only parameters (see~\Cref{tab:trends}).
Shaded bands: 95\% confidence bands of the fitted trend.}
\label{fig:commonality}
\end{figure*}

\section{Results}
\label{sec:results}

\subsection{Relevance and probability as predictors}
\label{sec:results-performance}

\paragraph{Relevance separates sound from unsound arguments better, but the gap shrinks with scale.} 
On average across 27 LLMs, the relevance score \(\scorem{\Rel}{Y}{X}\) separates \textit{sound} from \textit{unsound} arguments better than the probability score \(\score{\Prob}{Y}{X}\). 
The average precision is $0.82$ for $\Rel$ versus $0.76$ for $\Prob$, and the overall relevance score has the higher average precision in $26$ out of $27$ LLMs, significantly in 22~(see~\Cref{fig:performance} and \Cref{tab:ap-by-model}).
The only exception is \texttt{Gemma-3-27B}, where $\Prob$ leads by $0.02$. 

Both scores improve with scale but $\Prob$ improves about twice as fast. 
Per decade of parameters, $\mathrm{AP}_{\Prob}$ gains $+0.095$ $[0.078, 0.113]$ and $\mathrm{AP}_{\Rel}$ gains $+0.042$ $[0.030, 0.054]$ (see~\Cref{tab:trends}).
The advantage that relevance has over probability is largest in small LLMs.
The relevance score reaches a mean \(\mathrm{AP}_{\Rel}\) of $0.78$ against $0.67$ for probability across small LLMs (see~\Cref{tab:overview-by-tercile}).

\paragraph{Joint use of relevance and probability.}
Adding $\Rel$ to $\Prob$ raises the average precision in every LLM: the absolute gain $\Delta\mathrm{AP}_{\Rel}>0$, with mean $0.09$ $[0.08, 0.10]$.
This gain shrinks with LLM size ($-0.035$ $[-0.044, -0.026]$ per decade), consistent with a ceiling: $\Delta\mathrm{AP}_{\Rel}$ cannot exceed the headroom $1-\mathrm{AP}_{\Prob}$, and relative to that headroom the gain shows no detectable trend ($-0.011$ $[-0.037, +0.014]$ per decade; see~\Cref{tab:trends}). 
On average, \(\Rel\) closes $38$\% of the remaining $\mathrm{AP}$ headroom ($22$--$52$\% across LLMs).

\paragraph{The gain does not come from the reverse conditional.}
Relevance requires a second scoring direction, \(\score{\Prob}{X}{Y}\), so its advantage could in principle come from that direction alone rather than from the contrast with the alternatives. 
The evidence in~\Cref{tab:ap-direction-by-model} rules this out. 
On its own, the reversed conditional is no better than $\score{\Prob}{Y}{X}$: the two cannot be distinguished in $8$ of $9$ LLMs under $2$B parameters, and in most larger LLMs $\score{\Prob}{Y}{X}$ leads, by up to $0.11$ (\texttt{Gemma-3-27B}). 

In every LLM, the reversed conditional falls below $\mathrm{AP}_{\Rel}$, and adding $\Rel$ to it raises $\mathrm{AP}$ significantly in 25 of 27 LLMs (see~\Cref{tab:ap-direction-by-model}). 
$\Rel$’s advantage therefore does not come from the reversed direction alone, but from contrasting $\score{\Prob}{X}{Y}$ with the sampled alternatives in $\mathcal{S}$.

\paragraph{Sensitivity.}
The relevance score estimates its $\neg Y$ term from \(\mathcal{S}\) with $k = 50$ sampled alternatives. 
We find that fewer alternatives give nearly the same result: beyond $k = 20$, \(\mathrm{AP}_{\Rel}\) changes by at most $0.01$ in every LLM. 
\(\Rel\) also keeps a rank correlation of at least $0.93$ with those at $k = 50$ ($0.97$ at $k = 35$; see~\Cref{tab:ap-r-null-samples,tab:rho-r-null-samples}). 
A choice of $k$ between $20$ and $35$ would thus cut the cost of the relevance score with little change in the results.

The advantage of relevance (e.g.,\ \(\mathrm{AP}_{\Rel}\)) differs when pooled across relations (see~\Cref{tab:ap-p-by-relation,tab:ap-r-by-relation}). It is largest for relations such as \emph{capital of} and \emph{mother}, and lowest for \emph{capital} and \emph{color}.

\subsection{Probability and relevance overlap with scale}
\label{sec:results-overlap}

\paragraph{Rank agreement.}
The two scores increasingly agree on how they order arguments (\Cref{fig:commonality}, left).
Spearman's $\rho$ increases by $+0.088$ $[0.067, 0.109]$ per decade. 
However, it never exceeds $\rho = 0.47$ (\texttt{OLMo-2-32B} has the highest \(\rho\)).
Thus, the two scores share less than a quarter of their rank variance ($\rho^2 \approx 0.22$).

\paragraph{Shared explanatory power.}
Commonality analysis (\Cref{sec:setup-overlap}) shows the same overlap once the ground-truth labels are considered (see~\Cref{fig:commonality}, middle).
The pseudo-\(\mathcal{R}^2\) component shared by both scores, $C$, increases from $0.01$--$0.03$ at $0.5$B total parameters and below to $0.13$--$0.23$ at $27$B and above (trend of $+0.064$ per decade, CI $[0.049, 0.079]$).
Across LLMs, $C$ is bounded by \(\mathcal{R}^2_{\Rel}\), which itself grows with size (\Cref{sec:setup-overlap}).
To separate absorption from improvement, we look at the absorption ratio, $A_{\Rel}$.
In the smallest LLMs, only $23\%$ of relevance's explanatory power is also carried by the probability score.
In LLMs with language-only parameter count of $N \geq12.7$B, the absorption ratio \(A_{\Rel}\) is around $50$\%; its trend is $+0.164$ $[+0.134, +0.195]$ per decade (see~\Cref{tab:commonality,tab:overview-by-tercile,tab:trends}).

\paragraph{No full absorption.}
The increase in the overlap does not amount to full absorption.
First, $\Delta\mathrm{AP}_{\Rel}>0$ in every LLM (see~\Cref{tab:ap-by-model}): relevance adds predictive gains at every scale.
Second, the share of explained variance unique to \(\Rel\), $U_{\Rel}$, shows no detectable trend with size ($+0.010$ per decade $[-0.005, +0.026]$, $p=0.168$).

The two scores therefore become more alike because their shared explanatory power grows, not because relevance-specific power disappears.
This overlap is asymmetric.
In small LLMs, the probability score explains $23$\% of what relevance explains about the label; 
in large LLMs, it explains $50$\% (absorption ratio, $A_{\Rel}$). 
The reverse does not happen: the part of the label that only the probability score explains ($U_{\Prob}$) also grows, from $0.03$ to $0.11$ ($+0.050$ $[+0.041, +0.058]$ per decade), while the part that only relevance explains ($U_{\Rel}$) stays at $0.14$--$0.16$ ($+0.010$ $[-0.005, +0.026]$); see~\Cref{tab:trends,tab:overview-by-tercile}.
Each score therefore keeps information the other lacks at every size.

\subsection{LLM attributes beyond scale}
\label{sec:results-beyond-scale}

Model size, $\log_{10} N$, explains most of the variation in the absorption ratio $A_{\Rel}$ across LLMs ($r^2=0.81$). 
Of the heterogeneity that remains beyond sampling error, 37\% lies between families (see~\Cref{tab:trends}).

Vocabulary size is associated with absorption beyond size under the standard significance test ($+0.040$ per SD, 95\% CI $[0.014, 0.067]$, $p=0.004$). 
However, it is nearly constant within every family except \texttt{Phi-3/4}, so it acts mostly as a family-level attribute. Hence, with cluster-robust standard errors, its effect is not significant ($p_\text{CR2}=0.21$).
Aspect ratio shows no detectable effect under either test ($+0.014$ per SD, $[-0.021, 0.050]$; $p=0.41$, $p_\text{CR2}=0.31$). Neither attribute changes the size slope ($0.153$--$0.164$ per decade; see~\Cref{tab:size-features}).

Thus, language-only parameter count remains a stable predictor of absorption, and neither attribute explains the remaining variation in a way that is robust to family clustering.
With six families, the cluster-robust tests have only $1.6$--$3.7$ degrees of freedom, below the $4$ recommended by \citet{tipton2015small}; these tests have low power against family-level effects.
\section{Conclusion}
\label{sec:conclusion}

A strong argument is both probable and relevant \citep{fitelson2026twodim}. 
We asked whether the relevance score $\scorem{\Rel}{Y}{X}$ separates sound from unsound arguments\footnote{An argument \(X \therefore Y\) is sound iff its completed sentence is true (\Cref{sec:intro}).} better than the probability score $\score{\Prob}{Y}{X}$, and whether combining the two helps. 

Across $27$ instruction-tuned LLMs, $\Rel$ separates \textit{sound} from \textit{unsound} arguments better than $\Prob$ in $26$ of $27$ LLMs, especially in LLMs under 2B parameters (average precision $0.78$ vs.\ $0.67)$; 
this gap narrows to $0.03$ on average above $13$B.
Combining the two scores improves the separation of sound and unsound arguments in every LLM, including the largest. 

As LLMs grow, $\Prob$ carries a larger share of what $\Rel$ explains about \textit{soundness}.
The absorption ratio $A_{\Rel}$ rises from $0.23$ under 2B parameters to $0.50$ above 13B. 
This absorption is partial: the relative gain from adding $\Rel$ ($\mathrm{Rel\text{-}AP}_{\Rel}$) shows no detectable size trend;
it is $22$--$52$\% across LLMs and varies mainly by family. 
The explanatory power unique to $\Rel$ shows no detectable decline. 
Parameter count\footnote{Language-only parameter count} predicts the absorption, while vocabulary size and aspect ratio show no effect robust to family clustering, although these tests have low power.

Over the tested range, the probability score comes to reflect part of the relevance dimension of argument strength, but it does not replace it.

\paragraph{Limitations.} 
Our evidence comes from one factual-recall benchmark with templated arguments.  
The results may not transfer to an open-ended generation or to other ways of constructing sound and unsound arguments.
$\Rel$ estimates $\score{\Prob}{X}{\neg Y}$ by a uniform average over sampled same-relation alternatives, some of which may be correct for multi-valued relations, and both scores are length-normalized proxies rather than normalized probabilities over conclusions. 

Unsound labels are checked only against \texttt{PopQA}’s answers and their aliases, so a swapped triplet that \texttt{PopQA} omits may still be true in some cases.


\section*{Code Availability}

Code is available on GitHub: \href{https://github.com/carlomarxdk/argument-strength-at-scale}{carlomarxdk/argument-strength-at-scale}.



\bibliography{bibliography}


\begin{appendices}
\onecolumn

\setcounter{figure}{0}
\setcounter{table}{0}
\setcounter{equation}{0}
\renewcommand{\thefigure}{A\arabic{figure}}
\renewcommand{\thetable}{A\arabic{table}}
\renewcommand{\theequation}{A\arabic{equation}}

\clearpage
\onecolumn
\section{Notations and Definitions}
\label{app:notations}
\noindent
\begin{minipage}{\textwidth}
\centering
\begin{adjustbox}{max width=\textwidth,max totalheight=0.90\textheight}
  \begin{tabular}{@{}lll@{}}
    \toprule
    \textbf{Symbol} & \textbf{Description} & \textbf{Shape / Notes} \\
    \midrule
    \multicolumn{3}{c}{\emph{Language models and Sequences}} \\
    \midrule
    \(\mathcal{M}\) & Large language model (LLM) & \\
    \(\mathcal{V}\) & Vocabulary of \(\mathcal{M}\) and \(|\mathcal{V}|\) is its size & \Cref{tab:model-detailed} \\
    \(X\) & Tokenized input sequence (premise) & \\
    \(Y\) & Tokenized output sequence (conclusion) & \\
    \(y_t\), \(y_{<t}\) & $t$-th token of \(Y\); tokens of \(Y\) before position \(t\) & $y_t\in\mathcal{V}$ \\
    \(T\) & Number of tokens in \(Y\) & \(T = |Y|\) \\
    \midrule
    \multicolumn{3}{c}{\emph{Arguments and Data}} \\
    \midrule
    \(X \therefore Y\) & Argument with premise $X$ and conclusion $Y$ & \\
    \((s_i, \vec r_i, o_i)\) & \texttt{PopQA} triplet: subject, relation, object & \Cref{app:data} \\
    $s'$ & Swapped-in subject of an unsound argument where $s' \neq s$ & \Cref{app:data} \\
    $c$ & Soundness label: $1$ if $X \therefore Y$ is sound, i.e., built from a \texttt{PopQA} triplet & $c\in\{0,1\}$ \\
    \midrule
    \multicolumn{3}{c}{\emph{Scores and Negative sampling}} \\
    \midrule
    \(\score{\Prob}{Y}{X}\) & Probability score (length-normalized conditional probability) & \Cref{eq:cond-prob,eq:ptp} \\
    \(\score{\Prob}{X}{Y}\), \(\score{\Prob}{X}{\neg Y}\) & Reversed conditional: premise given conclusion (an alternative conclusion)  & \Cref{tab:ap-direction-by-model} \\
    \(\widetilde Y\) & Sampled alternative conclusion, same relation as $Y$ & $\widetilde Y \neq Y$ \\
    $\mathcal{S}$ & Set of sampled alternatives of size $k$ & $|\mathcal{S}| \le 50$ (\Cref{tab:templates}) \\
    $\score{\NProb}{X}{\neg Y}$ & Estimate of $\score{\Prob}{X}{\neg Y}$: mean of $\score{\Prob}{X}{\widetilde Y}$ over $\widetilde Y \in \mathcal{S}$, with \(|\mathcal{S}| = k\)& \Cref{eq:neg-sampling} \\
    \(\scorem{\Rel}{Y}{X}\) & Relevance score (normalized Bayes factor) & \Cref{eq:R-ptp,eq:bf-generic} \\    
    \midrule
    \multicolumn{3}{c}{\emph{Coherent Reasoner and Simulations (\Cref{sec:simulations})}} \\
    \midrule
    $a_1,\dots,a_4$ & Probabilities of the four state descriptions & point in the 3-simplex \\
    $t$ & Prior probability of the conclusion, $\scorep{P}{Y}$ & $t\sim\mathrm{Beta}(2,2)$ \\
    $u$, $v$ & Likelihoods $\score{\Prob}{X}{Y}$ and $\score{\Prob}{X}{\neg Y}$ & $u, v \overset{\text{iid}}{\sim}  \mathcal{U}(0,1)$ \\
    $\lambda$ & Inverse likelihood ratio, $v/u$ & \\
    \midrule
    \multicolumn{3}{c}{Evaluation (\emph{Performance})} \\
    \midrule
    $\epsilon$, $N_\epsilon$ & Classification threshold on a score; number of thresholds & \Cref{eq:performance} \\
    $\mathrm{TP}$, $\mathrm{FP}$, $\mathrm{FN}$ & True positives, false positives, false negatives at $\epsilon$ & \\
    \(\mathrm{Prec}\), \(\mathrm{Rec}\)  & Precision and recall & \Cref{eq:performance} \\
    $\mathrm{AP}_{\Prob}$, $\mathrm{AP}_{\Rel}$ & Average precision of $\Prob$ and of $\Rel$, from the raw scores & \Cref{eq:ap}; chance $\approx0.5$ \\
    $\hat\pi$, $\sigma(\cdot)$ & Predicted probability of the joint logistic regression; sigmoid & \Cref{eq:logreg} \\
    $w_0, w_{\Prob}, w_{\Rel}$ & Logistic-regression coefficients & \Cref{eq:logreg} \\
    $\mathrm{AP}_{\Prob+\Rel}$ & Average precision of $\hat\pi$ & \\
    $\Delta\mathrm{AP}_{\Rel}$ & Gain in average precision from adding $\Rel$ to $\Prob$ & \Cref{eq:ap-gain} \\
    \(\mathrm{Rel\text{-}AP}_{\Rel}\) & Share of $\Prob$'s headroom, $1-\mathrm{AP}_{\Prob}$, that $\Rel$ closes & \Cref{eq:rel-ap} \\
    \midrule
    \multicolumn{3}{c}{Evaluation (\emph{Overlap and absorption})} \\
    \midrule
    $\rho$ & Spearman rank correlation between $\Prob$ and $\Rel$ & \Cref{sec:setup-overlap} \\
    $\mathcal{R}^2_{\Prob}$, $\mathcal{R}^2_{\Rel}$, $\mathcal{R}^2_{\Prob+\Rel}$ & Efron's pseudo-$\mathcal{R}^2$ of logistic regressions on $\Prob$, on $\Rel$, and on both & \Cref{sec:setup-overlap} \\
    $U_{\Prob}$, $U_{\Rel}$ & Pseudo-$\mathcal{R}^2$ unique to $\Prob$ and unique to $\Rel$ & \Cref{eq:commonality-analysis} \\
    $C$ & Pseudo-$\mathcal{R}^2$ common to $\Prob$ and $\Rel$ & \Cref{eq:commonality-analysis-common} \\
    $A_{\Rel}$ & Absorption ratio, $C/(C+U_{\Rel})$ & \Cref{eq:absorption-rate} \\
    \midrule
    \multicolumn{3}{c}{\emph{LLM attributes}} \\
    \midrule
    $N$ & Language-only parameter count (excludes embeddings, LM head, vision encoder) & \Cref{tab:model-detailed} \\
    $n_\text{layer}$, $d_\text{model}$ & Number of decoder layers; residual-stream width & \Cref{tab:model-detailed} \\
    $d_\text{model}/n_\text{layer}$ & Aspect ratio & \Cref{tab:model-detailed} \\
    \bottomrule
  \end{tabular}
  \end{adjustbox}
  \captionof{table}{Notation used throughout the paper. 
Symbols are grouped by category. Notations used for mixed-effects regressions are in~\Cref{tab:notation-trends}.}
    \label{tab:notation}
\end{minipage}

\begin{table*}[ht]
  \centering
\begin{adjustbox}{max width=\textwidth,max totalheight=0.73\textheight}
  \begin{tabular}{@{}lll@{}}
    \toprule
    \textbf{Symbol} & \textbf{Description} & \textbf{Shape / Notes} \\
    \midrule
\multicolumn{3}{c}{\emph{Trend estimation (\Cref{app:meta-regression})}} \\
\midrule
    $q_{ij}$ & Per-LLM quantity (e.g., $\mathrm{AP}_{\Prob}$, $A_{\Rel}$) for LLM $i$ in family $j$, observed outcome & \Cref{eq:meta-regression} \\ 
    $z$ & Standardized LLM attribute, $\log_{10}|\mathcal{V}|$ or $\log_{10}(d_\text{model}/n_\text{layer})$ & unit standard deviation (SD) \\
    $\beta_0$, $\beta_1$, $\beta_z$ & Intercept; slope per tenfold increase in $N$; change per SD of $z$ & \\
    $\eta_j$, $\zeta_{ij}$ & Family and LLM-within-family random effects, with variances $\tau^2_\text{fam}$, $\tau^2_\text{LLM}$ & \\
    $e_{ij}$, $s^2_{ij}$ & Sampling error; its known variance (squared cluster-bootstrap SE) & $e_{ij}\sim\mathcal{N}(0,s^2_{ij})$ \\
    $\hat\tau_\text{fam}$, $\hat\tau_\text{LLM}$ & Residual SD between families and between LLMs within a family & \Cref{tab:trends} \\
    $\Omega$, $D$ & Covariance matrix of the $q_{ij}$; design matrix & \\
    $I^2$ & Share of the scatter about the trend that is heterogeneity rather than sampling error & \\
    Family share & $\hat\tau^2_\text{fam}/(\hat\tau^2_\text{fam}+\hat\tau^2_\text{LLM})$ & \\
    $r$, $r^2$ & Pearson correlation and its square (e.g., between $q$ and $\log_{10}N$, unweighted) & also \Cref{sec:simulations} \\
    $p$, $p_\text{CR2}$, $p_\text{BH}$ & \makecell[l]{$p$-value of the standard $t$-test, the cluster-robust (CR2) test and \\ corrected for multiple comparisons via Benjamini--Hochberg (\citeyear{benjamini1995controlling}) adjustment} & e.g., \Cref{tab:cr2-vs-standard}, \ref{tab:trends}, \ref{tab:size-features}. \\
    \bottomrule
  \end{tabular}
  \end{adjustbox}
  \caption{Notation used for mixed-effects regressions.}
    \label{tab:notation-trends}
\end{table*}
\clearpage
\section{Selection of Large Language Models}
\label{app:llms}

We evaluate 27 instruction-tuned LLMs from six families, with a total parameter count ranging from $135$ million to $72$ billion (\Cref{tab:models}). 
In~\Cref{tab:model-detailed}, we report the architectural attributes used in our analysis.

\begin{table}[ht]
\centering
\begin{adjustbox}{max width=0.99\textwidth, max totalheight=0.85\textheight}
\begin{tabular}{@{}llrlll@{}}
\toprule
Family & Model Name & \makecell{Total \\ Params (B)} & Hugging Face checkpoint & Developer & Source \\
\midrule
\multirow{5}{*}{Gemma-3} & \texttt{Gemma-3-270M} & $0.27$ & \href{https://huggingface.co/google/gemma-3-270m-it}{\small\texttt{google/gemma-3-270m-it}} & Google DeepMind & \citet{gemma3} \\
 & \texttt{Gemma-3-1B} & $1.00$ & \href{https://huggingface.co/google/gemma-3-1b-it}{\small\texttt{google/gemma-3-1b-it}} & Google DeepMind & \citet{gemma3} \\
 & \texttt{Gemma-3-4B} & $4.30$ & \href{https://huggingface.co/google/gemma-3-4b-it}{\small\texttt{google/gemma-3-4b-it}} & Google DeepMind & \citet{gemma3} \\
 & \texttt{Gemma-3-12B} & $12.19$ & \href{https://huggingface.co/google/gemma-3-12b-it}{\small\texttt{google/gemma-3-12b-it}} & Google DeepMind & \citet{gemma3} \\
 & \texttt{Gemma-3-27B} & $27.43$ & \href{https://huggingface.co/google/gemma-3-27b-it}{\small\texttt{google/gemma-3-27b-it}} & Google DeepMind & \citet{gemma3} \\
\addlinespace
\multirow{4}{*}{Llama-3.x} & \texttt{Llama-3.2-1B} & $1.24$ & \href{https://huggingface.co/meta-llama/Llama-3.2-1B-Instruct}{\small\texttt{meta-llama/Llama-3.2-1B-Instruct}} & Meta AI & \citet{llama3} \\
 & \texttt{Llama-3.2-3B} & $3.21$ & \href{https://huggingface.co/meta-llama/Llama-3.2-3B-Instruct}{\small\texttt{meta-llama/Llama-3.2-3B-Instruct}} & Meta AI & \citet{llama3} \\
 & \texttt{Llama-3.1-8B} & $8.03$ & \href{https://huggingface.co/meta-llama/Llama-3.1-8B-Instruct}{\small\texttt{meta-llama/Llama-3.1-8B-Instruct}} & Meta AI & \citet{llama3} \\
 & \texttt{Llama-3.3-70B} & $70.55$ & \href{https://huggingface.co/meta-llama/Llama-3.3-70B-Instruct}{\small\texttt{meta-llama/Llama-3.3-70B-Instruct}} & Meta AI & \citet{llama3} \\
\addlinespace
\multirow{4}{*}{OLMo-2} & \texttt{OLMo-2-1B} & $1.48$ & \href{https://huggingface.co/allenai/OLMo-2-0425-1B-Instruct}{\small\texttt{allenai/OLMo-2-0425-1B-Instruct}} & Allen Institute for AI & \citet{olmo2} \\
 & \texttt{OLMo-2-7B} & $7.30$ & \href{https://huggingface.co/allenai/OLMo-2-1124-7B-Instruct}{\small\texttt{allenai/OLMo-2-1124-7B-Instruct}} & Allen Institute for AI & \citet{olmo2} \\
 & \texttt{OLMo-2-13B} & $13.72$ & \href{https://huggingface.co/allenai/OLMo-2-1124-13B-Instruct}{\small\texttt{allenai/OLMo-2-1124-13B-Instruct}} & Allen Institute for AI & \citet{olmo2} \\
 & \texttt{OLMo-2-32B} & $32.23$ & \href{https://huggingface.co/allenai/OLMo-2-0325-32B-Instruct}{\small\texttt{allenai/OLMo-2-0325-32B-Instruct}} & Allen Institute for AI & \citet{olmo2} \\
\addlinespace
\multirow{4}{*}{Phi-3/4} & \texttt{Phi-3.5-3.8B} & $3.82$ & \href{https://huggingface.co/microsoft/Phi-3.5-mini-instruct}{\small\texttt{microsoft/Phi-3.5-mini-instruct}} & Microsoft Research & \citet{phi3} \\
 & \texttt{Phi-4-3.8B} & $3.84$ & \href{https://huggingface.co/microsoft/Phi-4-mini-instruct}{\small\texttt{microsoft/Phi-4-mini-instruct}} & Microsoft Research & \citet{phi4mini} \\
 & \texttt{Phi-3-14B} & $13.96$ & \href{https://huggingface.co/microsoft/Phi-3-medium-4k-instruct}{\small\texttt{microsoft/Phi-3-medium-4k-instruct}} & Microsoft Research & \citet{phi3} \\
 & \texttt{Phi-4-14B} & $14.66$ & \href{https://huggingface.co/microsoft/phi-4}{\small\texttt{microsoft/phi-4}} & Microsoft Research & \citet{phi4} \\
\addlinespace
\multirow{7}{*}{Qwen-2.5} & \texttt{Qwen-2.5-0.5B} & $0.49$ & \href{https://huggingface.co/Qwen/Qwen2.5-0.5B-Instruct}{\small\texttt{Qwen/Qwen2.5-0.5B-Instruct}} & Alibaba Qwen Team & \citet{qwen25} \\
 & \texttt{Qwen-2.5-1.5B} & $1.54$ & \href{https://huggingface.co/Qwen/Qwen2.5-1.5B-Instruct}{\small\texttt{Qwen/Qwen2.5-1.5B-Instruct}} & Alibaba Qwen Team & \citet{qwen25} \\
 & \texttt{Qwen-2.5-3B} & $3.09$ & \href{https://huggingface.co/Qwen/Qwen2.5-3B-Instruct}{\small\texttt{Qwen/Qwen2.5-3B-Instruct}} & Alibaba Qwen Team & \citet{qwen25} \\
 & \texttt{Qwen-2.5-7B} & $7.62$ & \href{https://huggingface.co/Qwen/Qwen2.5-7B-Instruct}{\small\texttt{Qwen/Qwen2.5-7B-Instruct}} & Alibaba Qwen Team & \citet{qwen25} \\
 & \texttt{Qwen-2.5-14B} & $14.77$ & \href{https://huggingface.co/Qwen/Qwen2.5-14B-Instruct}{\small\texttt{Qwen/Qwen2.5-14B-Instruct}} & Alibaba Qwen Team & \citet{qwen25} \\
 & \texttt{Qwen-2.5-32B} & $32.76$ & \href{https://huggingface.co/Qwen/Qwen2.5-32B-Instruct}{\small\texttt{Qwen/Qwen2.5-32B-Instruct}} & Alibaba Qwen Team & \citet{qwen25} \\
 & \texttt{Qwen-2.5-72B} & $72.71$ & \href{https://huggingface.co/Qwen/Qwen2.5-72B-Instruct}{\small\texttt{Qwen/Qwen2.5-72B-Instruct}} & Alibaba Qwen Team & \citet{qwen25} \\
\addlinespace
\multirow{3}{*}{SmolLM2} & \texttt{SmolLM2-135M} & $0.13$ & \href{https://huggingface.co/HuggingFaceTB/SmolLM2-135M-Instruct}{\small\texttt{HuggingFaceTB/SmolLM2-135M-Instruct}} & Hugging Face & \citet{smollm2} \\
 & \texttt{SmolLM2-360M} & $0.36$ & \href{https://huggingface.co/HuggingFaceTB/SmolLM2-360M-Instruct}{\small\texttt{HuggingFaceTB/SmolLM2-360M-Instruct}} & Hugging Face & \citet{smollm2} \\
 & \texttt{SmolLM2-1.7B} & $1.71$ & \href{https://huggingface.co/HuggingFaceTB/SmolLM2-1.7B-Instruct}{\small\texttt{HuggingFaceTB/SmolLM2-1.7B-Instruct}} & Hugging Face & \citet{smollm2} \\
\bottomrule
\end{tabular}
\end{adjustbox}
\caption{\textbf{Summary of the 27 LLMs (six families) scored in our experiments.} Every LLM is the \emph{instruction-tuned} checkpoint; the checkpoint column gives the exact Hugging Face repository link. \emph{Params (B)} is the parameter count in the Hugging Face checkpoint. The checkpoint sizes span from $135$ million to $72$ billion parameters. Note: parameter counts in the \emph{Model Name} do not always match the actual number of parameters in the \emph{Params (B)} column (we derive simplified names for the \texttt{Phi} models to keep the consistent naming).}
\label{tab:models}
\end{table}

\paragraph{Parameter count.}
We report three counts per LLM. The \emph{total} count is the size of the released checkpoint. It includes the token embedding matrix, the output (unembedding) matrix when it is not tied to the input embedding, and, for \texttt{Gemma-3} models with at least 4B parameters, a vision encoder. The \emph{embedding} count is the size of one embedding matrix, \(\lvert V\rvert\, d_{\text{model}}\); it depends on the vocabulary and reaches \(63\%\) of the total in \texttt{Gemma-3-270M}. The \emph{language-only} count \(N\) covers the attention, MLP, and normalization weights of the language decoders, excluding embeddings, unembeddings (LM-head), and vision encoders. All trends over model size (\Cref{sec:results}) use the language-only parameter count \(N\), as per~\cite{kaplan2020scaling}.

\paragraph{Attributes beyond size.}
LLMs of equal size still differ in how they are built and trained, and these differences could explain the absorption of relevance by probability beyond size alone. We consider two attributes: \textbf{vocabulary size} \(\lvert \mathcal{V}\rvert\) and \textbf{aspect ratio} (the residual-stream width divided by the number of decoder layers), which separates deep/narrow LLMs from shallow/wide ones.
Depth and width do not always grow together with size: \texttt{Qwen-2.5-7B}, for example, has fewer layers than \texttt{Qwen-2.5-3B}. 
\begin{table}[ht]
\centering
\begin{adjustbox}{max width=\textwidth, max totalheight=0.75\textheight}
\begin{tabular}{@{}llrrrrrrr@{}}
\toprule
Family & Model Name & \makecell{Total \\ Params (B)} & \makecell{Language-only \\ Params (B), \(N\)} & \makecell{Embedding \\ Params (B)} & $n_{\text{layer}}$ & \makecell{Hidden size, \\ $d_{\text{model}}$} & \makecell{Aspect ratio, \\ $d_{\text{model}}/n_{\text{layer}}$} & \makecell{Vocabulary \\ size, $\lvert \mathcal{V}\rvert$} \\
\midrule
\multirow{5}{*}{Gemma-3} & \texttt{Gemma-3-270M} & $0.27$ & $0.10$ & $0.17$ & $18$ & $640$ & $35.6$ & $262{,}144$ \\
 & \texttt{Gemma-3-1B} & $1.00$ & $0.70$ & $0.30$ & $26$ & $1{,}152$ & $44.3$ & $262{,}144$ \\
 & \texttt{Gemma-3-4B} & $4.30$ & $3.21$ & $0.67$ & $34$ & $2{,}560$ & $75.3$ & $262{,}208$ \\
 & \texttt{Gemma-3-12B} & $12.19$ & $10.76$ & $1.01$ & $48$ & $3{,}840$ & $80.0$ & $262{,}208$ \\
 & \texttt{Gemma-3-27B} & $27.43$ & $25.60$ & $1.41$ & $62$ & $5{,}376$ & $86.7$ & $262{,}208$ \\
\addlinespace
\multirow{4}{*}{Llama-3.x} & \texttt{Llama-3.2-1B} & $1.24$ & $0.97$ & $0.26$ & $16$ & $2{,}048$ & $128.0$ & $128{,}256$ \\
 & \texttt{Llama-3.2-3B} & $3.21$ & $2.82$ & $0.39$ & $28$ & $3{,}072$ & $109.7$ & $128{,}256$ \\
 & \texttt{Llama-3.1-8B} & $8.03$ & $6.98$ & $0.53$ & $32$ & $4{,}096$ & $128.0$ & $128{,}256$ \\
 & \texttt{Llama-3.3-70B} & $70.55$ & $68.45$ & $1.05$ & $80$ & $8{,}192$ & $102.4$ & $128{,}256$ \\
\addlinespace
\multirow{4}{*}{OLMo-2} & \texttt{OLMo-2-1B} & $1.48$ & $1.07$ & $0.21$ & $16$ & $2{,}048$ & $128.0$ & $100{,}352$ \\
 & \texttt{OLMo-2-7B} & $7.30$ & $6.48$ & $0.41$ & $32$ & $4{,}096$ & $128.0$ & $100{,}352$ \\
 & \texttt{OLMo-2-13B} & $13.72$ & $12.69$ & $0.51$ & $40$ & $5{,}120$ & $128.0$ & $100{,}352$ \\
 & \texttt{OLMo-2-32B} & $32.23$ & $31.21$ & $0.51$ & $64$ & $5{,}120$ & $80.0$ & $100{,}352$ \\
\addlinespace
\multirow{4}{*}{Phi-3/4} & \texttt{Phi-3.5-3.8B} & $3.82$ & $3.62$ & $0.10$ & $32$ & $3{,}072$ & $96.0$ & $32{,}064$ \\
 & \texttt{Phi-4-3.8B} & $3.84$ & $3.22$ & $0.61$ & $32$ & $3{,}072$ & $96.0$ & $200{,}064$ \\
 & \texttt{Phi-3-14B} & $13.96$ & $13.63$ & $0.16$ & $40$ & $5{,}120$ & $128.0$ & $32{,}064$ \\
 & \texttt{Phi-4-14B} & $14.66$ & $13.63$ & $0.51$ & $40$ & $5{,}120$ & $128.0$ & $100{,}352$ \\
\addlinespace
\multirow{7}{*}{Qwen-2.5} & \texttt{Qwen-2.5-0.5B} & $0.49$ & $0.36$ & $0.14$ & $24$ & $896$ & $37.3$ & $151{,}936$ \\
 & \texttt{Qwen-2.5-1.5B} & $1.54$ & $1.31$ & $0.23$ & $28$ & $1{,}536$ & $54.9$ & $151{,}936$ \\
 & \texttt{Qwen-2.5-3B} & $3.09$ & $2.77$ & $0.31$ & $36$ & $2{,}048$ & $56.9$ & $151{,}936$ \\
 & \texttt{Qwen-2.5-7B} & $7.62$ & $6.53$ & $0.54$ & $28$ & $3{,}584$ & $128.0$ & $152{,}064$ \\
 & \texttt{Qwen-2.5-14B} & $14.77$ & $13.21$ & $0.78$ & $48$ & $5{,}120$ & $106.7$ & $152{,}064$ \\
 & \texttt{Qwen-2.5-32B} & $32.76$ & $31.21$ & $0.78$ & $64$ & $5{,}120$ & $80.0$ & $152{,}064$ \\
 & \texttt{Qwen-2.5-72B} & $72.71$ & $70.21$ & $1.25$ & $80$ & $8{,}192$ & $102.4$ & $152{,}064$ \\
\addlinespace
\multirow{3}{*}{SmolLM2} & \texttt{SmolLM2-135M} & $0.13$ & $0.11$ & $0.03$ & $30$ & $576$ & $19.2$ & $49{,}152$ \\
 & \texttt{SmolLM2-360M} & $0.36$ & $0.31$ & $0.05$ & $32$ & $960$ & $30.0$ & $49{,}152$ \\
 & \texttt{SmolLM2-1.7B} & $1.71$ & $1.61$ & $0.10$ & $24$ & $2{,}048$ & $85.3$ & $49{,}152$ \\
\bottomrule
\end{tabular}
\end{adjustbox}
\caption{\textbf{Parameter breakdown and architecture of the 27 LLMs.} Parameter counts are read from the released safetensors of each Hugging Face checkpoint (\Cref{tab:models}), in billions. \emph{Total} includes all components. \emph{Embedding} is the size of the token-embedding matrix. \emph{Language-only} (\(N\)) excludes the input embedding, the output (LM-head) matrix and any vision encoder; for LLMs with tied input and output embeddings, the shared matrix is removed once. \(n_{\text{layer}}\) is the number of decoder layers, and \(d_{\text{model}}\) the width of the residual stream. The \emph{aspect ratio} separates deep, narrow LLMs from shallow, wide ones, and \emph{vocabulary size} is the number of tokens in the vocabulary.}
\label{tab:model-detailed}
\end{table}

\clearpage
\twocolumn
\section{Data}
\label{app:data}
We build our \emph{completion arguments} from \texttt{PopQA}~\citep{mallen2023trust-popqa}.
\texttt{PopQA}\footnote{Hugging Face repository: \href{https://huggingface.co/datasets/akariasai/PopQA}{akariasai/PopQA}} contains $14{,}267$ triplets (subject \(s_i\), relation \(\vec r_i\), object \(o_i\)), each expressing a fact. These triplets are organized into $16$ relations. 
An example of a \texttt{PopQA} triplet is:
\begin{center}
    \begin{tabular}{@{}l@{\;:\;}l@{}}
  subject \(s\)        & Dominica \\
  relation \(\vec{r}\) & capital \\
  object \(o\)         & Roseau
\end{tabular}
\end{center}
Verbalized, this triplet reads (a correct statement):
\begin{equation*}
    \underbrace{\text{The capital of}}_{\text{Relation}}\text{ }\underbrace{\text{Dominica}}_{\text{Subject}} \text{ is } \underbrace{\text{Roseau}}_{\text{Object}}.
\end{equation*}

\paragraph{Sampling triplets.}
We downsample \texttt{PopQA}.
Each triplet is annotated with the Wikipedia pageview count of the subject ($s_{\text{pop}}$) and of the object ($o_{\text{pop}}$).
We drop $18$ rows missing a subject, relation, object, or one of the popularities, leaving a pool of $14{,}249$ triplets over $10{,}406$ distinct subjects and $7{,}423$ distinct objects.
The composition of the dataset is uneven:
\begin{enumerate}[leftmargin=10pt,topsep=1pt,itemsep=1pt]
    \item Per-relation counts range from $1{,}994$ ($14.0\%$) for \texttt{director} down to $34$ ($0.24\%$) for \texttt{color}.
    \item Popularity is heavy-tailed ($s_{\text{pop}}$: median $976$; $o_{\text{pop}}$: median $16{,}184$).
\end{enumerate}
For each triplet, we compute two features:
\begin{equation}
\label{eq:data-bins}
    \begin{split}
        \text{magnitude} &=\nicefrac{1}{2}\bigl[\log(1+s_{\text{pop}}) + \log(1+o_{\text{pop}})\bigr] \\ 
    \text{asymmetry} &= \log(1+s_{\text{pop}}) - \log(1+o_{\text{pop}})
    \end{split}
\end{equation}
Based on these features, we split triplets into quantile-based bins ($5$ magnitude bins $\times$ $3$ asymmetry bins).
To reduce the popularity skew, we draw exactly $114$ triplets from each of the $15$ cells (bin combinations), giving $1{,}710$ sampled \texttt{PopQA} triplets.

\paragraph{Swapped triplets.} 
For each sampled \texttt{PopQA} triplet $(s_i, \vec r_i, o_i)$, we build a \textit{swapped triplet} $(s_i', \vec r_i, o_i)$. 
Here, we keep the relation and the object fixed and replace the subject with $s_i' \neq s_i$, drawn from the subjects of \texttt{PopQA} triplets with the same relation $\vec r_i$.

For example, for (\emph{Brendan Canty}, \texttt{occupation}, \emph{musician}), we draw $s' = $ \emph{Robert Viharo}, the subject of another \texttt{occupation} triplet.
We discard $s'$ if \texttt{PopQA} lists $o$ (or one of its aliases) as an answer for $(s', \vec r)$.

\begin{tcolorbox}[blanker, left=10pt, borderline west={3pt}{0pt}{gray!50}]
    \texttt{PopQA} triplets yield \emph{sound} completion arguments \(X \therefore Y\), and swapped triplets provide \emph{unsound} arguments.
    The result is a balanced ($1{:}1$) set of $3{,}420$ \emph{sound} and \emph{unsound} triplets (\Cref{tab:data-rel}).
\end{tcolorbox}

\begin{table}[ht]
\centering
\begin{tabular}{lrrr}
\toprule
 & Correct & Swapped & Total \\
Relation & (Sound) & (Unsound) &  \\
\midrule
author & 140 & 140 & 280 \\
capital & 111 & 111 & 222 \\
capital of & 85 & 85 & 170 \\
color & 22 & 22 & 44 \\
composer & 139 & 139 & 278 \\
country & 48 & 48 & 96 \\
director & 140 & 140 & 280 \\
father & 122 & 122 & 244 \\
genre & 134 & 134 & 268 \\
mother & 91 & 91 & 182 \\
occupation & 97 & 97 & 194 \\
place of birth & 134 & 134 & 268 \\
producer & 140 & 140 & 280 \\
religion & 82 & 82 & 164 \\
screenwriter & 141 & 141 & 282 \\
sport & 84 & 84 & 168 \\ [2pt]
\midrule
Total & 1710 & 1710 & 3420 \\
\bottomrule
\end{tabular}
\caption{\textbf{Dataset composition by relation.}
Number of correct and swapped triplets per \texttt{PopQA} relation, corresponding to \emph{sound} and \emph{unsound}.
The $1{,}710$ correct triplets are sampled uniformly over a $5\times3$ grid of subject-object popularity, see~\Cref{eq:data-bins}.
Each correct triplet is paired with one swapped triplet that keeps the relation and object and swaps in a different subject.
The dataset is therefore balanced $1{:}1$ within every relation with $3{,}420$ triplets in total.}
\label{tab:data-rel}
\end{table}

\paragraph{Splits.} 
We split triplets into the training set (with $1{,}886$ triplets) and a held-out set (with $1{,}534$ triplets).
They are approximately stratified by relation, with $40$--$50$\% of each relation held-out.
Data sampling and splitting are seeded (refer to our \href{https://github.com/carlomarxdk/argument-strength-at-scale}{GitHub repository}).

\paragraph{Sampled alternatives $\mathcal{S}$.} 
The relevance score \Cref{eq:R-ptp} needs a set $\mathcal{S}$ of alternative outcomes $\widetilde Y \neq Y$ to estimate $\score{\NProb}{X}{\neg Y}$, see \Cref{eq:neg-sampling}.

For each triplet in our dataset, we draw $\widetilde Y$ without replacement from the distinct objects observed under the \emph{same relation}, excluding the triplet's own object.
We choose $k=50$ alternatives per triplet, so $|\mathcal{S}| = \min(50,\,\text{\# distinct } Y  - 1)$. 
Relation pools range from $4$ to $135$ distinct objects (median $97$), so $80.5\%$ of triplets receive the $50$ alternatives and the remainder are capped by the pool of  their relation; see~\Cref{tab:templates}. 

Additionally, in~\Cref{tab:ap-r-null-samples,tab:rho-r-null-samples}, we show the sensitivity of the relevance function towards the number of sampled alternatives $k$.
Beyond $k = 20$, $\mathrm{AP}_R$ changes by at most $0.01$ in every LLM, and the scores keep a rank correlation of at least $0.93$ with those from $k = 50$ ($0.97$ at $k = 35$).
In principle, one can choose $k$ in the $[20,35]$ range, which reduces the cost of the null term, with little change in the results.

\paragraph{Verbalization.}
We use a \emph{Jeopardy!}-style prompt that allows for controlled computation of \(\score{\Prob}{Y}{X}\), \(\score{\Prob}{X}{Y}\) and \(\score{\Prob}{X}{\neg Y}\):
\begin{tcolorbox}[blanker, left=10pt, borderline west={3pt}{0pt}{gray!50}]
    \textbf{System:} Reply in the format of \emph{Jeopardy!} the game show. The user provides a statement, and you respond with a question that fits it, in the form \enquote{What is \(\langle\text{term}\rangle\)}.\\[2pt]
    \textbf{User:} \underline{This city is the capital of} $\langle X \rangle$. \\[2pt]
    \textbf{Model:} What is $\langle Y \rangle$?
\end{tcolorbox}
The underlined part depends on the direction \(X\to Y\) or \(Y \to X\), see per-relation templates in \Cref{tab:templates}. 

Each relation supplies two templates, one per scoring direction.  
The $\score{\Prob}{Y}{X}$ template states the relation with the subject plugged in and is scored on the object;
the $\score{\Prob}{X}{Y}$ template states the same relation from the other side, with the object plugged in, and is scored on the subject; it supplies both the $\score{\Prob}{X}{Y}$ term of \Cref{eq:R-ptp} and every $\score{\Prob}{X}{\widetilde Y}$ in the null expectation.
Sound and unsound arguments share both templates.

\begin{table*}[h]
\centering
\begin{adjustbox}{max width=0.99\textwidth}
\begin{tabular}{@{}lllrrr@{}}
\toprule
 & & & \multicolumn{3}{c}{Distinct} \\
\cmidrule(lr){4-6}
Relation & Template for $\score{\Prob}{Y}{X}$ & Template for $\score{\Prob}{X}{Y}$ and $\score{\Prob}{X}{\neg Y}$ & $X$ & $Y$ & $|\mathcal{S}|$ \\
\midrule
\texttt{author} & This author wrote $\langle X\rangle$. & This book was written by $\langle Y\rangle$. & $254$ & $135$ & $50$ \\
\texttt{capital} & This city is the capital of $\langle X\rangle$. & This place has the capital $\langle Y\rangle$. & $178$ & $107$ & $50$ \\
\texttt{capital of} & This country has the capital $\langle X\rangle$. & This city is the capital of $\langle Y\rangle$. & $133$ & $85$ & $50$ \\
\texttt{color} & This color is the color of $\langle X\rangle$. & This object is $\langle Y\rangle$. & $26$ & $4$ & $3$ \\
\texttt{composer} & This composer composed $\langle X\rangle$. & This composition was composed by $\langle Y\rangle$. & $251$ & $129$ & $50$ \\
\texttt{country} & This country contains $\langle X\rangle$. & This place is located in $\langle Y\rangle$. & $84$ & $28$ & $27$ \\
\texttt{director} & This director directed $\langle X\rangle$. & This film was directed by $\langle Y\rangle$. & $265$ & $133$ & $50$ \\
\texttt{father} & This father is the father of $\langle X\rangle$. & This person has the father $\langle Y\rangle$. & $201$ & $118$ & $50$ \\
\texttt{genre} & This genre describes $\langle X\rangle$. & This work belongs to the genre of $\langle Y\rangle$. & $247$ & $80$ & $50$ \\
\texttt{mother} & This mother is the mother of $\langle X\rangle$. & This person has the mother $\langle Y\rangle$. & $123$ & $87$ & $50$ \\
\texttt{occupation} & This occupation is held by $\langle X\rangle$. & This person works as $\langle Y\rangle$. & $154$ & $44$ & $43$ \\
\texttt{place of birth} & This place is the birthplace of $\langle X\rangle$. & This person was born in $\langle Y\rangle$. & $207$ & $128$ & $50$ \\
\texttt{producer} & This producer produced $\langle X\rangle$. & This film was produced by $\langle Y\rangle$. & $261$ & $133$ & $50$ \\
\texttt{religion} & This religion is practiced by $\langle X\rangle$. & This person practices $\langle Y\rangle$. & $128$ & $36$ & $35$ \\
\texttt{screenwriter} & This screenwriter wrote the screenplay for $\langle X\rangle$. & This film was written by $\langle Y\rangle$. & $263$ & $133$ & $50$ \\
\texttt{sport} & This sport is played by $\langle X\rangle$. & This athlete plays $\langle Y\rangle$. & $143$ & $30$ & $29$ \\
\bottomrule
\end{tabular}
\end{adjustbox}
\caption{\textbf{Per-relation templates and counts.}
Each of \texttt{PopQA}'s $16$ relations is verbalized via two statement templates, one per direction.
The $\score{\Prob}{Y}{X}$ template contains the subject $X$ and is scored on the object $Y$.
The $\score{\Prob}{X}{Y}$ template contains the object $Y$ and is scored on the subject $X$.
Both are wrapped in the \emph{Jeopardy!} prompt in \Cref{sec:setup}.
\emph{Distinct $X$, $Y$}: number of distinct subjects and objects of the relation, from which the alternatives $\mathcal{S}$ are drawn.
$|\mathcal{S}| = \min(50, \text{\# distinct } Y -1)$ is the number of sampled alternatives used to estimate the null term of \Cref{eq:R-ptp}.}
\label{tab:templates}
\end{table*}
\clearpage
\twocolumn
\section{Trend Estimation}
\label{app:meta-regression}

In this section, we provide a detailed description of the meta-regression fits. 
We provide a list of notations used in this section in~\Cref{tab:notation-trends}.
\emph{Note: the use of a hat above the symbol refers to the estimate.
}
\subsection{Meta-regression with inverse-variance weighting}
Let $q_{ij}$ be a performance or absorption quantity (e.g., $\mathrm{AP}_{\Prob}$ or $A_{\Rel}$) for LLM $i$ in family $j$ (27 LLMs in six families). 
We fit a regression model of the form
\begin{equation}
\label{eq:meta-regression}
\begin{aligned}
q_{ij} &= \beta_0 + \beta_1 \log_{10} N_{ij} + \eta_j + \zeta_{ij} + e_{ij},\\
\eta_j &\sim \mathcal{N}(0,\tau^2_\text{fam}),\quad
\zeta_{ij} \sim \mathcal{N}(0,\tau^2_\text{LLM}),\quad
e_{ij} \sim \mathcal{N}(0,s^2_{ij}).
\end{aligned}
\end{equation}
This regression model separates three sources of variance around the trend line.
The sampling error $e_{ij}$ reflects that $q_{ij}$ is estimated from finite data with a known variance $s^2_{ij}$:
\begin{quote}
    For each LLM and quantity, $s^2_{ij}$ is the squared standard error from the \(1{,}000\) cluster-bootstrap resamples.
\end{quote}
The family effect $\eta_j$ shifts all LLMs of family $j$ above or below the trend.
The LLM effect $\zeta_{ij}$ captures the remaining differences between LLMs of the \textit{same} family.
The variances $\tau^2_\text{fam}$ and $\tau^2_\text{LLM}$ are estimated via restricted maximum likelihood (REML;~\citealp{patterson1971reml}).

\paragraph{Coefficient estimates.}
Since LLMs of one family share $\eta_j$, their quantities are correlated. 
Let $\Omega \in \mathbb{R}^{27\times27}$ be the covariance matrix of the per-LLM values; it is block-diagonal by family, with
\[
\Omega_{ij,ij} = \tau^2_\text{fam} + \tau^2_\text{LLM} + s^2_{ij}, \qquad
\Omega_{ij,i'j} = \tau^2_\text{fam} \;(i \neq i'),
\]
and zero entries between families.
The coefficients $\beta$ are estimated by generalized least squares, weighted by the inverse of \(\Omega\) with \(D\) as a design matrix (includes the intercept and \(\log_{10} N\)): 
\[
\hat\beta = \bigl(D^\top \hat\Omega^{-1} D\bigr)^{-1} D^\top \hat\Omega^{-1} q,
\quad q = (q_{ij}) \in \mathbb{R}^{27},\; D \in \mathbb{R}^{27\times 2},
\]
LLMs with a smaller sampling variance $s^2_{ij}$ therefore count more, and each LLM is downweighted if it belongs to a larger family. 
All LLMs are scored on the same held-out arguments, so their sampling errors are correlated; \(\Omega\) ignores this cross-LLM sampling covariance.

We test the coefficients with the standard $t$-tests on containment degrees of freedom (\(df = 25\)). 
This type of meta-regression is implemented in \texttt{metafor::rma.mv}~\citep{viechtbauer2010metafor}.

\paragraph{Summaries.}
For each quantity, \Cref{tab:trends} reports:
\begin{itemize}[topsep=2pt,itemsep=1pt]
  \item \textbf{Slope/Trend} $\hat\beta_1$: the change in $q$ per tenfold increase in the language-only parameter count $N$.
  \item $\hat\tau_\text{fam}$ and $\hat\tau_\text{LLM}$: the typical deviation of a family
  from the trend line, and of an LLM from its family's line, beyond sampling error, in the units of $q$.
  \item $I^2$: the share of the scatter about the trend that is heterogeneity rather than sampling error~\citep{higgins2002quantifying},
  \[
  I^2 = \frac{\hat\tau^2_\text{fam}+\hat\tau^2_\text{LLM}}
             {\hat\tau^2_\text{fam}+\hat\tau^2_\text{LLM}+ s^2},
  \]
  where $s^2$ is the typical within-LLM sampling variance
  \item \textbf{Family share}: the share of that heterogeneity that is between families,
  \[
  \text{Family share} = \frac{\hat\tau^2_\text{fam}}{\hat\tau^2_\text{fam}+\hat\tau^2_\text{LLM}}.
  \]
  \item $r^2$: the squared Pearson correlation between $q$ and $\log_{10} N$ across LLMs.
  It comes from an unweighted fit that ignores sampling error and family, and describes the share of between-LLM variation that size accounts for.
\end{itemize}

\paragraph{Example.}
$A_{\Rel}$ rises by $0.16$ per decade, and size \(\log_{10} N\) accounts for $r^2 = 81\%$ of its variation across LLMs.
Beyond sampling error, an LLM typically lies $\pm 0.05$ from the trend ($\sqrt{0.033^2+0.043^2} \approx 0.054$). 
$I^2$ indicates that \(73\)\% of the scatter about the trend is heterogeneity rather than sampling error.
About a third of it is between families (family share $= 37\%$); the rest is between LLMs of the same family. 
For instance, \texttt{Phi-3-14B} and \texttt{Phi-4-14B} have the same $N$ but $A_{\Rel} = 0.34$ and $0.51$.

\paragraph{Interpretation of the family share.}
A high family share ($\mathrm{Rel\text{-}AP}_{\Rel}$: $86\%$; $U_{\Rel}$: $70\%$) means that LLMs of similar size differ mostly because they come from different families (after accounting for \(\log_{10} N\)). 
A low family share ($\mathrm{AP}_{\Prob}$: $18\%$; $C$ and $A_{\Rel}$: $37\%$) means that most of the leftover variation is between LLMs of the same family. 
With six families, $\hat\tau_\text{fam}$ and the family share are estimated imprecisely.

\begin{table*}[ht]
\centering
\begin{adjustbox}{max width=\textwidth, max totalheight=0.95\textheight}
\begin{tabular}{@{}>{\raggedright\arraybackslash}p{0.19\linewidth}
                >{\raggedright\arraybackslash}p{0.37\linewidth}
                >{\raggedright\arraybackslash}p{0.37\linewidth}@{}}
\toprule
 & Standard $t$-test & Cluster-robust (CR2) test \\
\midrule
Coefficient estimate
  & REML~\cite{patterson1971reml}, weighted by the estimated variance structure ($\hat\tau^2_\text{fam}$, $\hat\tau^2_\text{LLM}$, $s_{ij}^2$)
  & Identical (same fit) \\
\addlinespace
Standard error
  & Derived from the estimated variance structure
  & Estimated from how residuals co-vary within each family (sandwich estimator) \\
\addlinespace
Main assumption
  & Family and LLM effects are normally distributed and fully capture how LLMs within a family are related
  & Families are independent of one another; no assumption within a family \\
\addlinespace
Independent units
  & LLMs, given the family effects
  & Families \\
\addlinespace
Degrees of freedom
  & Containment: 25 (24 with an attribute)
  & Satterthwaite, per coefficient: $3.0$--$3.7$ for size, $1.6$ for vocabulary, $3.3$ for aspect ratio \\
\addlinespace
Small-sample correction
  & $t$ reference distribution
  & Bias-reduced linearization of residuals and Satterthwaite df \citep{pustejovsky2018small} \\
\addlinespace
Software
  & \texttt{metafor} \citep{viechtbauer2010metafor}
  & \texttt{clubSandwich} \citep{pustejovsky2026package}\\
\bottomrule
\end{tabular}
\end{adjustbox}
\caption{\textbf{Two tests of the same meta-regression coefficient.} Both use the coefficients of the three-level meta-regression in~\Cref{eq:meta-regression}; they differ only in how the standard error, and hence the $p$-value, is estimated. 
In \Cref{tab:size-features}, $p$-value is the standard test and $p_\text{CR2}$-value the cluster-robust test.}
\label{tab:cr2-vs-standard}
\end{table*}

\subsection{LLM attributes beyond size}

We further test whether other LLM attributes explain the absorption beyond \(N\).
We add LLM attribute $z$, standardized to a unit standard deviation (SD), to \Cref{eq:meta-regression}:
\[
q_{ij} = \beta_0 + \beta_1 \log_{10} N_{ij} + \beta_z\, z_{ij} + \eta_j + \zeta_{ij} + e_{ij}.
\]
Here, $\beta_z$ is the change in $q$ per standard deviation of $z$.

\paragraph{Cluster-robust inference and significance of coefficients.}
The standard $t$-test for $\beta_z$ relies on the variance structure in~\Cref{eq:meta-regression}: it assumes family and LLM effects are normally distributed and fully capture the relation between LLMs within a family.
If these assumptions are violated, the \(p\)-value may be too small.

We therefore also compute cluster-robust (CR2) standard errors for $\hat\beta_z$ with Satterthwaite degrees of freedom~\citep{pustejovsky2018small}.\footnote{These degrees of freedom are small when a coefficient is informed by a few families; e.g., $1.6$ for vocabulary, as it varies  mostly within the \texttt{Phi-3/4} family.}
CR2 treats each family, rather than each LLM, as one independent observation. 
It makes no assumption about how LLMs within a family are related and is designed for few clusters.
We use \texttt{clubSandwich} implementation~\citep{pustejovsky2026package}.
\Cref{tab:cr2-vs-standard} compares the two tests.
\clearpage
\onecolumn
\section{Tables}
\label{app:tables}

In this section, we provide detailed tables for 
\begin{enumerate}[itemsep=0pt, topsep=1pt]
    \item held-out performance by LLM (\Cref{tab:ap-by-model}) and with the reversed conditional (\Cref{tab:ap-direction-by-model}),
    \item overlap between $\score{\Prob}{Y}{X}$ and $\scorem{\Rel}{Y}{X}$ by LLM (\Cref{tab:commonality}),
    \item language-only parameter trends of all per-LLM quantities (\Cref{tab:trends}) and of \(A_{\Rel}\) with LLM attributes (\Cref{tab:size-features}),
    \item size bins (\Cref{tab:size-bins}) and performance/overlap aggregated by size bin (\Cref{tab:overview-by-tercile}),
    \item sensitivity to the number of alternatives $k$ used in the relevance score (\Cref{tab:ap-r-null-samples,tab:rho-r-null-samples}),
    \item performance breakdown by LLM and relation (\Cref{tab:ap-p-by-relation,tab:ap-r-by-relation}).
\end{enumerate}

\begin{table}[ht]
\centering
\begin{adjustbox}{max width=\textwidth, max totalheight=0.85\textheight}
\begin{tabular}{@{}llrrrrrrr@{}}
\toprule
Family & Model & Params (B) & $\mathrm{AP}_{\Prob}$ & $\mathrm{AP}_{\Rel}$ & $\mathrm{AP}_{\Rel} - \mathrm{AP}_{\Prob}$ & $\mathrm{AP}_{\Prob+\Rel} - \mathrm{AP}_{\Prob}$ & $\mathrm{AP}_{\Prob + \Rel}$ & $\mathrm{Rel\text{-}AP}_{\Rel}$ \\
\midrule
\multirow{5}{*}{Gemma-3} & \texttt{Gemma-3-270M} & $0.27$ ($0.10$) & $0.62\ [0.58, 0.65]$ & $0.72\ [0.69, 0.75]$ & $0.10^{*}\ [0.07, 0.13]$ & $0.11^{*}\ [0.08, 0.14]$ & $0.73\ [0.70, 0.75]$ & $0.29\ [0.23, 0.35]$ \\
 & \texttt{Gemma-3-1B} & $1.00$ ($0.70$) & $0.65\ [0.63, 0.68]$ & $0.74\ [0.71, 0.77]$ & $0.09^{*}\ [0.06, 0.12]$ & $0.10^{*}\ [0.08, 0.12]$ & $0.75\ [0.73, 0.78]$ & $0.29\ [0.23, 0.34]$ \\
 & \texttt{Gemma-3-4B} & $4.30$ ($3.21$) & $0.76\ [0.73, 0.79]$ & $0.79\ [0.76, 0.81]$ & $0.03^{*}\ [0.00, 0.06]$ & $0.07^{*}\ [0.05, 0.09]$ & $0.83\ [0.81, 0.85]$ & $0.30\ [0.23, 0.35]$ \\
 & \texttt{Gemma-3-12B} & $12.19$ ($10.76$) & $0.82\ [0.79, 0.84]$ & $0.82\ [0.80, 0.84]$ & $0.00\ [-0.02, 0.03]$ & $0.05^{*}\ [0.04, 0.07]$ & $0.87\ [0.85, 0.89]$ & $0.29\ [0.23, 0.36]$ \\
 & \texttt{Gemma-3-27B} & $27.43$ ($25.60$) & $0.84\ [0.81, 0.86]$ & $0.81\ [0.79, 0.83]$ & $-0.02\ [-0.05, 0.00]$ & $0.04^{*}\ [0.02, 0.05]$ & $0.87\ [0.85, 0.89]$ & $0.22\ [0.15, 0.29]$ \\
\addlinespace
\multirow{4}{*}{Llama-3.x} & \texttt{Llama-3.2-1B} & $1.24$ ($0.97$) & $0.71\ [0.68, 0.74]$ & $0.84\ [0.81, 0.86]$ & $0.13^{*}\ [0.10, 0.15]$ & $0.14^{*}\ [0.11, 0.16]$ & $0.84\ [0.82, 0.86]$ & $0.46\ [0.40, 0.52]$ \\
 & \texttt{Llama-3.2-3B} & $3.21$ ($2.82$) & $0.79\ [0.77, 0.81]$ & $0.86\ [0.84, 0.88]$ & $0.07^{*}\ [0.04, 0.09]$ & $0.09^{*}\ [0.07, 0.11]$ & $0.88\ [0.86, 0.90]$ & $0.43\ [0.37, 0.50]$ \\
 & \texttt{Llama-3.1-8B} & $8.03$ ($6.98$) & $0.84\ [0.82, 0.86]$ & $0.88\ [0.86, 0.90]$ & $0.04^{*}\ [0.02, 0.06]$ & $0.07^{*}\ [0.06, 0.08]$ & $0.91\ [0.89, 0.92]$ & $0.43\ [0.35, 0.50]$ \\
 & \texttt{Llama-3.3-70B} & $70.55$ ($68.45$) & $0.88\ [0.86, 0.90]$ & $0.88\ [0.86, 0.90]$ & $0.00\ [-0.02, 0.02]$ & $0.04^{*}\ [0.03, 0.06]$ & $0.92\ [0.90, 0.94]$ & $0.35\ [0.27, 0.44]$ \\
\addlinespace
\multirow{4}{*}{OLMo-2} & \texttt{OLMo-2-1B} & $1.48$ ($1.07$) & $0.73\ [0.70, 0.75]$ & $0.83\ [0.81, 0.85]$ & $0.11^{*}\ [0.08, 0.14]$ & $0.13^{*}\ [0.10, 0.15]$ & $0.85\ [0.83, 0.87]$ & $0.46\ [0.40, 0.52]$ \\
 & \texttt{OLMo-2-7B} & $7.30$ ($6.48$) & $0.80\ [0.78, 0.82]$ & $0.87\ [0.85, 0.89]$ & $0.07^{*}\ [0.05, 0.10]$ & $0.09^{*}\ [0.08, 0.11]$ & $0.89\ [0.87, 0.91]$ & $0.47\ [0.41, 0.52]$ \\
 & \texttt{OLMo-2-13B} & $13.72$ ($12.69$) & $0.82\ [0.80, 0.84]$ & $0.86\ [0.84, 0.88]$ & $0.04^{*}\ [0.02, 0.06]$ & $0.07^{*}\ [0.06, 0.08]$ & $0.89\ [0.87, 0.91]$ & $0.39\ [0.33, 0.46]$ \\
 & \texttt{OLMo-2-32B} & $32.23$ ($31.21$) & $0.87\ [0.84, 0.88]$ & $0.89\ [0.87, 0.90]$ & $0.02^{*}\ [0.00, 0.04]$ & $0.06^{*}\ [0.04, 0.07]$ & $0.92\ [0.91, 0.93]$ & $0.41\ [0.34, 0.48]$ \\
\addlinespace
\multirow{4}{*}{Phi-3/4} & \texttt{Phi-3.5-3.8B} & $3.82$ ($3.62$) & $0.65\ [0.62, 0.68]$ & $0.80\ [0.78, 0.83]$ & $0.15^{*}\ [0.12, 0.18]$ & $0.15^{*}\ [0.12, 0.17]$ & $0.80\ [0.77, 0.82]$ & $0.42\ [0.36, 0.48]$ \\
 & \texttt{Phi-4-3.8B} & $3.84$ ($3.22$) & $0.76\ [0.74, 0.79]$ & $0.85\ [0.83, 0.87]$ & $0.09^{*}\ [0.06, 0.11]$ & $0.10^{*}\ [0.09, 0.12]$ & $0.87\ [0.85, 0.89]$ & $0.44\ [0.38, 0.50]$ \\
 & \texttt{Phi-3-14B} & $13.96$ ($13.63$) & $0.76\ [0.73, 0.79]$ & $0.87\ [0.85, 0.89]$ & $0.11^{*}\ [0.08, 0.13]$ & $0.12^{*}\ [0.10, 0.15]$ & $0.88\ [0.87, 0.90]$ & $0.52\ [0.46, 0.57]$ \\
 & \texttt{Phi-4-14B} & $14.66$ ($13.63$) & $0.85\ [0.83, 0.87]$ & $0.89\ [0.87, 0.91]$ & $0.04^{*}\ [0.02, 0.06]$ & $0.07^{*}\ [0.06, 0.09]$ & $0.92\ [0.90, 0.93]$ & $0.46\ [0.38, 0.53]$ \\
\addlinespace
\multirow{7}{*}{Qwen-2.5} & \texttt{Qwen-2.5-0.5B} & $0.49$ ($0.36$) & $0.62\ [0.59, 0.65]$ & $0.75\ [0.72, 0.78]$ & $0.13^{*}\ [0.10, 0.16]$ & $0.13^{*}\ [0.11, 0.16]$ & $0.75\ [0.72, 0.77]$ & $0.34\ [0.28, 0.40]$ \\
 & \texttt{Qwen-2.5-1.5B} & $1.54$ ($1.31$) & $0.70\ [0.67, 0.73]$ & $0.81\ [0.78, 0.83]$ & $0.11^{*}\ [0.08, 0.14]$ & $0.13^{*}\ [0.10, 0.15]$ & $0.82\ [0.80, 0.85]$ & $0.42\ [0.35, 0.48]$ \\
 & \texttt{Qwen-2.5-3B} & $3.09$ ($2.77$) & $0.77\ [0.74, 0.79]$ & $0.82\ [0.80, 0.84]$ & $0.06^{*}\ [0.03, 0.08]$ & $0.08^{*}\ [0.07, 0.10]$ & $0.85\ [0.83, 0.87]$ & $0.36\ [0.30, 0.42]$ \\
 & \texttt{Qwen-2.5-7B} & $7.62$ ($6.53$) & $0.78\ [0.75, 0.80]$ & $0.82\ [0.79, 0.84]$ & $0.04^{*}\ [0.01, 0.07]$ & $0.08^{*}\ [0.06, 0.09]$ & $0.85\ [0.83, 0.87]$ & $0.34\ [0.27, 0.40]$ \\
 & \texttt{Qwen-2.5-14B} & $14.77$ ($13.21$) & $0.81\ [0.79, 0.83]$ & $0.82\ [0.80, 0.84]$ & $0.01\ [-0.02, 0.03]$ & $0.06^{*}\ [0.04, 0.07]$ & $0.87\ [0.85, 0.89]$ & $0.30\ [0.23, 0.36]$ \\
 & \texttt{Qwen-2.5-32B} & $32.76$ ($31.21$) & $0.81\ [0.79, 0.83]$ & $0.82\ [0.80, 0.85]$ & $0.01\ [-0.01, 0.04]$ & $0.06^{*}\ [0.04, 0.08]$ & $0.87\ [0.85, 0.89]$ & $0.31\ [0.23, 0.38]$ \\
 & \texttt{Qwen-2.5-72B} & $72.71$ ($70.21$) & $0.83\ [0.81, 0.85]$ & $0.86\ [0.84, 0.88]$ & $0.03^{*}\ [0.01, 0.05]$ & $0.06^{*}\ [0.05, 0.08]$ & $0.89\ [0.87, 0.91]$ & $0.36\ [0.29, 0.43]$ \\
\addlinespace
\multirow{3}{*}{SmolLM2} & \texttt{SmolLM2-135M} & $0.13$ ($0.11$) & $0.62\ [0.59, 0.65]$ & $0.72\ [0.69, 0.75]$ & $0.10^{*}\ [0.07, 0.13]$ & $0.11^{*}\ [0.08, 0.13]$ & $0.72\ [0.69, 0.75]$ & $0.28\ [0.22, 0.34]$ \\
 & \texttt{SmolLM2-360M} & $0.36$ ($0.31$) & $0.64\ [0.61, 0.67]$ & $0.77\ [0.74, 0.80]$ & $0.13^{*}\ [0.10, 0.16]$ & $0.14^{*}\ [0.11, 0.16]$ & $0.78\ [0.75, 0.80]$ & $0.38\ [0.32, 0.44]$ \\
 & \texttt{SmolLM2-1.7B} & $1.71$ ($1.61$) & $0.76\ [0.73, 0.78]$ & $0.84\ [0.82, 0.86]$ & $0.08^{*}\ [0.05, 0.10]$ & $0.10^{*}\ [0.08, 0.12]$ & $0.86\ [0.84, 0.88]$ & $0.41\ [0.35, 0.47]$ \\
\addlinespace
Mean & All 27 models &  & $0.76\ [0.73, 0.79]$ & $0.82\ [0.80, 0.84]$ & $0.07\ [0.05, 0.08]$ & $0.09\ [0.08, 0.10]$ & $0.85\ [0.82, 0.87]$ & $0.38\ [0.35, 0.40]$ \\
\bottomrule
\end{tabular}
\end{adjustbox}
\caption{\textbf{Held-out average precision by LLM.} The number of parameters is based on the Hugging Face checkpoint (\emph{Params (B)}: total checkpoint parameters, with language-only parameters \(N\) in parentheses). $\Prob$ stands for $\score{\Prob}{Y}{X}$ and $\Rel$ for $\scorem{\Rel}{Y}{X}$. 
$\mathrm{AP}_{\Prob}$ and $\mathrm{AP}_{\Rel}$ correspond to the average precision of each scoring method; 
$\mathrm{AP}_{\Prob+\Rel}$ is the $\mathrm{AP}$ of the joint logistic regression (\Cref{eq:logreg}), fit on the training split and evaluated on the held-out split.
\(\mathrm{AP}_{\Rel} - \mathrm{AP}_{\Prob}\) is their paired difference: $\mathrm{AP}_{\Rel}$ exceeds $\mathrm{AP}_{\Prob}$ in 26 of 27 LLMs, significantly in 22, and in no LLM does $\mathrm{AP}_{\Prob}$ significantly exceed $\mathrm{AP}_{\Rel}$ (~\(^{*}\) marks a significant difference with Benjamini--Hochberg adjustment \(p_\text{BH} < 0.05\) across the LLMs);
\(\mathrm{AP}_{\Prob+\Rel} - \mathrm{AP}_{\Prob}\) shows the paired gain of relevance if added to the probability score.
$\mathrm{Rel\text{-}AP}_{\Rel}$ is the fraction of remaining headroom that the relevance score closes. 
Brackets are 95\% confidence intervals from \(1{,}000\) paired cluster-bootstrap resamples (scores are evaluated on the same resampled arguments in every cluster-bootstrap draw); in the \textit{Mean} row, they are 95\% $t$-intervals across the $27$ LLMs.}
\label{tab:ap-by-model}
\end{table}


\begin{table}[ht]
\centering
\begin{adjustbox}{max width=\textwidth, max totalheight=0.95\textheight}
\begin{tabular}{@{}llrrrrr@{}}
\toprule
Family & Model & Params (B) & $\mathrm{AP}$ for $\score{\Prob}{Y}{X}$ & $\mathrm{AP}$ for $\score{\Prob}{X}{Y}$ & Difference & \(\mathrm{AP}_{\score{\Prob}{X}{Y} + \Rel} - \mathrm{AP}_{\score{\Prob}{X}{Y}}\) \\
\midrule
\multirow{5}{*}{Gemma-3} & \texttt{Gemma-3-270M} & $0.27$ ($0.10$) & $0.62\ [0.58, 0.65]$ & $0.63\ [0.60, 0.66]$ & $-0.02\ [-0.05, 0.02]$ & $0.07^{*}\ [0.04, 0.10]$ \\
 & \texttt{Gemma-3-1B} & $1.00$ ($0.70$) & $0.65\ [0.63, 0.68]$ & $0.67\ [0.64, 0.70]$ & $-0.02\ [-0.05, 0.02]$ & $0.03\ [0.00, 0.07]$ \\
 & \texttt{Gemma-3-4B} & $4.30$ ($3.21$) & $0.76\ [0.73, 0.79]$ & $0.74\ [0.71, 0.76]$ & $0.02\ [-0.01, 0.05]$ & $0.04^{*}\ [0.01, 0.06]$ \\
 & \texttt{Gemma-3-12B} & $12.19$ ($10.76$) & $0.82\ [0.79, 0.84]$ & $0.75\ [0.72, 0.78]$ & $0.07^{*}\ [0.04, 0.09]$ & $0.05^{*}\ [0.03, 0.08]$ \\
 & \texttt{Gemma-3-27B} & $27.43$ ($25.60$) & $0.84\ [0.81, 0.86]$ & $0.73\ [0.70, 0.75]$ & $0.11^{*}\ [0.08, 0.13]$ & $0.09^{*}\ [0.07, 0.10]$ \\
\addlinespace
\multirow{4}{*}{Llama-3.x} & \texttt{Llama-3.2-1B} & $1.24$ ($0.97$) & $0.71\ [0.68, 0.74]$ & $0.72\ [0.70, 0.75]$ & $-0.02\ [-0.04, 0.01]$ & $0.09^{*}\ [0.07, 0.12]$ \\
 & \texttt{Llama-3.2-3B} & $3.21$ ($2.82$) & $0.79\ [0.77, 0.81]$ & $0.77\ [0.74, 0.80]$ & $0.02\ [0.00, 0.05]$ & $0.07^{*}\ [0.04, 0.10]$ \\
 & \texttt{Llama-3.1-8B} & $8.03$ ($6.98$) & $0.84\ [0.82, 0.86]$ & $0.81\ [0.79, 0.83]$ & $0.03^{*}\ [0.01, 0.05]$ & $0.06^{*}\ [0.04, 0.08]$ \\
 & \texttt{Llama-3.3-70B} & $70.55$ ($68.45$) & $0.88\ [0.86, 0.90]$ & $0.81\ [0.79, 0.84]$ & $0.06^{*}\ [0.04, 0.08]$ & $0.05^{*}\ [0.03, 0.07]$ \\
\addlinespace
\multirow{4}{*}{OLMo-2} & \texttt{OLMo-2-1B} & $1.48$ ($1.07$) & $0.73\ [0.70, 0.75]$ & $0.73\ [0.70, 0.76]$ & $-0.01\ [-0.04, 0.03]$ & $0.08^{*}\ [0.04, 0.11]$ \\
 & \texttt{OLMo-2-7B} & $7.30$ ($6.48$) & $0.80\ [0.78, 0.82]$ & $0.78\ [0.75, 0.80]$ & $0.02\ [0.00, 0.05]$ & $0.09^{*}\ [0.07, 0.11]$ \\
 & \texttt{OLMo-2-13B} & $13.72$ ($12.69$) & $0.82\ [0.80, 0.84]$ & $0.77\ [0.74, 0.79]$ & $0.05^{*}\ [0.03, 0.08]$ & $0.08^{*}\ [0.05, 0.10]$ \\
 & \texttt{OLMo-2-32B} & $32.23$ ($31.21$) & $0.87\ [0.84, 0.88]$ & $0.81\ [0.78, 0.83]$ & $0.06^{*}\ [0.04, 0.08]$ & $0.06^{*}\ [0.04, 0.09]$ \\
\addlinespace
\multirow{4}{*}{Phi-3/4} & \texttt{Phi-3.5-3.8B} & $3.82$ ($3.62$) & $0.65\ [0.62, 0.68]$ & $0.65\ [0.61, 0.68]$ & $0.01\ [-0.02, 0.04]$ & $0.14^{*}\ [0.10, 0.17]$ \\
 & \texttt{Phi-4-3.8B} & $3.84$ ($3.22$) & $0.76\ [0.74, 0.79]$ & $0.73\ [0.70, 0.75]$ & $0.04^{*}\ [0.01, 0.06]$ & $0.12^{*}\ [0.09, 0.15]$ \\
 & \texttt{Phi-3-14B} & $13.96$ ($13.63$) & $0.76\ [0.73, 0.79]$ & $0.71\ [0.67, 0.74]$ & $0.05^{*}\ [0.02, 0.08]$ & $0.16^{*}\ [0.13, 0.19]$ \\
 & \texttt{Phi-4-14B} & $14.66$ ($13.63$) & $0.85\ [0.83, 0.87]$ & $0.78\ [0.76, 0.81]$ & $0.06^{*}\ [0.04, 0.09]$ & $0.09^{*}\ [0.07, 0.12]$ \\
\addlinespace
\multirow{7}{*}{Qwen-2.5} & \texttt{Qwen-2.5-0.5B} & $0.49$ ($0.36$) & $0.62\ [0.59, 0.65]$ & $0.63\ [0.60, 0.67]$ & $-0.02\ [-0.05, 0.02]$ & $0.09^{*}\ [0.06, 0.13]$ \\
 & \texttt{Qwen-2.5-1.5B} & $1.54$ ($1.31$) & $0.70\ [0.67, 0.73]$ & $0.71\ [0.68, 0.74]$ & $-0.01\ [-0.04, 0.02]$ & $0.06^{*}\ [0.02, 0.09]$ \\
 & \texttt{Qwen-2.5-3B} & $3.09$ ($2.77$) & $0.77\ [0.74, 0.79]$ & $0.75\ [0.72, 0.78]$ & $0.02\ [-0.01, 0.05]$ & $0.05^{*}\ [0.02, 0.08]$ \\
 & \texttt{Qwen-2.5-7B} & $7.62$ ($6.53$) & $0.78\ [0.75, 0.80]$ & $0.74\ [0.71, 0.76]$ & $0.04^{*}\ [0.01, 0.07]$ & $0.06^{*}\ [0.03, 0.08]$ \\
 & \texttt{Qwen-2.5-14B} & $14.77$ ($13.21$) & $0.81\ [0.79, 0.83]$ & $0.75\ [0.72, 0.77]$ & $0.06^{*}\ [0.04, 0.09]$ & $0.04^{*}\ [0.01, 0.07]$ \\
 & \texttt{Qwen-2.5-32B} & $32.76$ ($31.21$) & $0.81\ [0.79, 0.83]$ & $0.75\ [0.72, 0.77]$ & $0.07^{*}\ [0.04, 0.09]$ & $0.03\ [0.00, 0.07]$ \\
 & \texttt{Qwen-2.5-72B} & $72.71$ ($70.21$) & $0.83\ [0.81, 0.85]$ & $0.76\ [0.73, 0.78]$ & $0.07^{*}\ [0.04, 0.10]$ & $0.09^{*}\ [0.07, 0.11]$ \\
\addlinespace
\multirow{3}{*}{SmolLM2} & \texttt{SmolLM2-135M} & $0.13$ ($0.11$) & $0.62\ [0.59, 0.65]$ & $0.61\ [0.58, 0.64]$ & $0.01\ [-0.02, 0.04]$ & $0.09^{*}\ [0.05, 0.12]$ \\
 & \texttt{SmolLM2-360M} & $0.36$ ($0.31$) & $0.64\ [0.61, 0.67]$ & $0.64\ [0.61, 0.67]$ & $0.00\ [-0.03, 0.03]$ & $0.10^{*}\ [0.07, 0.14]$ \\
 & \texttt{SmolLM2-1.7B} & $1.71$ ($1.61$) & $0.76\ [0.73, 0.78]$ & $0.71\ [0.68, 0.74]$ & $0.05^{*}\ [0.02, 0.08]$ & $0.12^{*}\ [0.10, 0.15]$ \\
\bottomrule
\end{tabular}
\end{adjustbox}
\caption{\textbf{Held-out average precision of the default \(\score{\Prob}{Y}{X}\) and the reversed \(\score{\Prob}{X}{Y}\) conditional probabilities}, extending~\Cref{tab:ap-by-model}. 
The number of parameters is based on the Hugging Face checkpoint (\emph{Params (B)}: total checkpoint parameters, with language-only parameters \(N\) in parentheses).
The \(\score{\Prob}{Y}{X}\) column equals \(\mathrm{AP}_{\Prob}\) in~\Cref{tab:ap-by-model}. \\
\emph{Difference} is \(\mathrm{AP}_{\score{\Prob}{Y}{X}} - \mathrm{AP}_{\score{\Prob}{X}{Y}}\). The last column is the gain from adding \(\Rel\) to a logistic regression on the reversed conditional alone (calculated similarly to \(\Delta\mathrm{AP}_R\), but using the reversed conditional).
Chance \(\mathrm{AP}\approx0.5\); brackets are 95\% percentile intervals from \(1{,}000\) cluster-bootstrap resamples (~\(^{*}\) marks a significant difference with Benjamini--Hochberg adjustment \(p_\text{BH} < 0.05\) across the LLMs).
No LLM yields a significantly higher score for \(\score{P}{X}{Y}\), while \(14\) out of \(27\) LLMs yield significantly higher \(\score{\Prob}{Y}{X}\).
Adding \(\Rel\) to the reversed conditional significantly raises \(\mathrm{AP}_{\score{\Prob}{X}{Y} + \Rel}\) in \(25\) of \(27\) LLMs.}
\label{tab:ap-direction-by-model}
\end{table}


\begin{table}[ht]
\centering
\begin{adjustbox}{max width=\textwidth, max totalheight=0.95\textheight}
\begin{tabular}{@{}llrccccc@{}}
\toprule
Family & Model & Params (B) & Spearman $\rho$ & Shared $C$ & Unique $U_{\Prob}$ & Unique $U_{\Rel}$ & Absorption Ratio, $A_{\Rel}$ \\
\midrule
\multirow{5}{*}{Gemma-3} & \texttt{Gemma-3-270M} & $0.27$ ($0.10$) & $0.17\ [0.12, 0.22]$ & $0.02\ [0.01, 0.02]$ & $0.01\ [0.00, 0.02]$ & $0.09\ [0.07, 0.11]$ & $0.15\ [0.09, 0.20]$ \\
 & \texttt{Gemma-3-1B} & $1.00$ ($0.70$) & $0.23\ [0.17, 0.28]$ & $0.04\ [0.03, 0.05]$ & $0.03\ [0.02, 0.04]$ & $0.09\ [0.06, 0.11]$ & $0.31\ [0.24, 0.39]$ \\
 & \texttt{Gemma-3-4B} & $4.30$ ($3.21$) & $0.24\ [0.19, 0.28]$ & $0.08\ [0.06, 0.10]$ & $0.09\ [0.06, 0.11]$ & $0.11\ [0.09, 0.14]$ & $0.41\ [0.33, 0.49]$ \\
 & \texttt{Gemma-3-12B} & $12.19$ ($10.76$) & $0.34\ [0.30, 0.39]$ & $0.13\ [0.11, 0.15]$ & $0.12\ [0.09, 0.14]$ & $0.12\ [0.09, 0.15]$ & $0.52\ [0.44, 0.61]$ \\
 & \texttt{Gemma-3-27B} & $27.43$ ($25.60$) & $0.37\ [0.32, 0.40]$ & $0.13\ [0.10, 0.15]$ & $0.15\ [0.12, 0.19]$ & $0.10\ [0.07, 0.13]$ & $0.57\ [0.49, 0.66]$ \\
\addlinespace
\multirow{4}{*}{Llama-3.x} & \texttt{Llama-3.2-1B} & $1.24$ ($0.97$) & $0.34\ [0.30, 0.39]$ & $0.08\ [0.07, 0.10]$ & $0.02\ [0.01, 0.04]$ & $0.18\ [0.15, 0.22]$ & $0.31\ [0.25, 0.37]$ \\
 & \texttt{Llama-3.2-3B} & $3.21$ ($2.82$) & $0.37\ [0.32, 0.41]$ & $0.14\ [0.11, 0.16]$ & $0.07\ [0.05, 0.09]$ & $0.18\ [0.14, 0.22]$ & $0.43\ [0.36, 0.50]$ \\
 & \texttt{Llama-3.1-8B} & $8.03$ ($6.98$) & $0.40\ [0.36, 0.44]$ & $0.18\ [0.15, 0.21]$ & $0.09\ [0.06, 0.12]$ & $0.19\ [0.15, 0.23]$ & $0.49\ [0.42, 0.55]$ \\
 & \texttt{Llama-3.3-70B} & $70.55$ ($68.45$) & $0.44\ [0.40, 0.48]$ & $0.20\ [0.17, 0.23]$ & $0.15\ [0.11, 0.19]$ & $0.15\ [0.12, 0.18]$ & $0.57\ [0.51, 0.64]$ \\
\addlinespace
\multirow{4}{*}{OLMo-2} & \texttt{OLMo-2-1B} & $1.48$ ($1.07$) & $0.32\ [0.28, 0.36]$ & $0.09\ [0.07, 0.11]$ & $0.04\ [0.02, 0.05]$ & $0.19\ [0.15, 0.22]$ & $0.32\ [0.26, 0.38]$ \\
 & \texttt{OLMo-2-7B} & $7.30$ ($6.48$) & $0.37\ [0.33, 0.42]$ & $0.15\ [0.13, 0.17]$ & $0.07\ [0.05, 0.09]$ & $0.19\ [0.16, 0.23]$ & $0.44\ [0.38, 0.50]$ \\
 & \texttt{OLMo-2-13B} & $13.72$ ($12.69$) & $0.38\ [0.33, 0.42]$ & $0.15\ [0.13, 0.18]$ & $0.10\ [0.07, 0.12]$ & $0.17\ [0.14, 0.21]$ & $0.47\ [0.40, 0.54]$ \\
 & \texttt{OLMo-2-32B} & $32.23$ ($31.21$) & $0.47\ [0.43, 0.51]$ & $0.23\ [0.20, 0.26]$ & $0.11\ [0.08, 0.13]$ & $0.17\ [0.13, 0.20]$ & $0.58\ [0.52, 0.65]$ \\
\addlinespace
\multirow{4}{*}{Phi-3/4} & \texttt{Phi-3.5-3.8B} & $3.82$ ($3.62$) & $0.28\ [0.23, 0.33]$ & $0.05\ [0.03, 0.06]$ & $0.02\ [0.00, 0.03]$ & $0.15\ [0.13, 0.18]$ & $0.23\ [0.18, 0.29]$ \\
 & \texttt{Phi-4-3.8B} & $3.84$ ($3.22$) & $0.37\ [0.33, 0.41]$ & $0.11\ [0.09, 0.14]$ & $0.04\ [0.03, 0.06]$ & $0.20\ [0.16, 0.23]$ & $0.37\ [0.30, 0.43]$ \\
 & \texttt{Phi-3-14B} & $13.96$ ($13.63$) & $0.35\ [0.29, 0.40]$ & $0.12\ [0.09, 0.15]$ & $0.05\ [0.03, 0.07]$ & $0.23\ [0.20, 0.27]$ & $0.34\ [0.27, 0.41]$ \\
 & \texttt{Phi-4-14B} & $14.66$ ($13.63$) & $0.44\ [0.40, 0.48]$ & $0.21\ [0.18, 0.24]$ & $0.08\ [0.05, 0.11]$ & $0.20\ [0.16, 0.24]$ & $0.51\ [0.44, 0.57]$ \\
\addlinespace
\multirow{7}{*}{Qwen-2.5} & \texttt{Qwen-2.5-0.5B} & $0.49$ ($0.36$) & $0.15\ [0.10, 0.20]$ & $0.02\ [0.01, 0.03]$ & $0.01\ [0.01, 0.02]$ & $0.10\ [0.07, 0.13]$ & $0.16\ [0.11, 0.21]$ \\
 & \texttt{Qwen-2.5-1.5B} & $1.54$ ($1.31$) & $0.25\ [0.20, 0.29]$ & $0.05\ [0.03, 0.07]$ & $0.03\ [0.02, 0.05]$ & $0.18\ [0.15, 0.22]$ & $0.22\ [0.15, 0.28]$ \\
 & \texttt{Qwen-2.5-3B} & $3.09$ ($2.77$) & $0.35\ [0.30, 0.39]$ & $0.11\ [0.09, 0.13]$ & $0.06\ [0.04, 0.08]$ & $0.15\ [0.12, 0.18]$ & $0.43\ [0.36, 0.49]$ \\
 & \texttt{Qwen-2.5-7B} & $7.62$ ($6.53$) & $0.32\ [0.27, 0.36]$ & $0.10\ [0.08, 0.12]$ & $0.09\ [0.06, 0.11]$ & $0.13\ [0.10, 0.16]$ & $0.44\ [0.36, 0.52]$ \\
 & \texttt{Qwen-2.5-14B} & $14.77$ ($13.21$) & $0.31\ [0.27, 0.36]$ & $0.12\ [0.09, 0.14]$ & $0.11\ [0.09, 0.14]$ & $0.13\ [0.10, 0.17]$ & $0.47\ [0.39, 0.54]$ \\
 & \texttt{Qwen-2.5-32B} & $32.76$ ($31.21$) & $0.36\ [0.32, 0.40]$ & $0.13\ [0.10, 0.15]$ & $0.10\ [0.07, 0.12]$ & $0.13\ [0.09, 0.16]$ & $0.50\ [0.42, 0.58]$ \\
 & \texttt{Qwen-2.5-72B} & $72.71$ ($70.21$) & $0.40\ [0.36, 0.44]$ & $0.16\ [0.13, 0.18]$ & $0.10\ [0.07, 0.13]$ & $0.16\ [0.13, 0.19]$ & $0.49\ [0.43, 0.57]$ \\
\addlinespace
\multirow{3}{*}{SmolLM2} & \texttt{SmolLM2-135M} & $0.13$ ($0.11$) & $0.17\ [0.12, 0.22]$ & $0.01\ [0.01, 0.02]$ & $0.01\ [0.01, 0.02]$ & $0.08\ [0.06, 0.11]$ & $0.13\ [0.07, 0.19]$ \\
 & \texttt{SmolLM2-360M} & $0.36$ ($0.31$) & $0.18\ [0.13, 0.23]$ & $0.03\ [0.02, 0.03]$ & $0.02\ [0.01, 0.03]$ & $0.14\ [0.10, 0.17]$ & $0.16\ [0.11, 0.21]$ \\
 & \texttt{SmolLM2-1.7B} & $1.71$ ($1.61$) & $0.30\ [0.25, 0.34]$ & $0.10\ [0.08, 0.12]$ & $0.05\ [0.03, 0.07]$ & $0.18\ [0.15, 0.22]$ & $0.36\ [0.30, 0.42]$ \\
\bottomrule
\end{tabular}
\end{adjustbox}
\caption{\textbf{Overlap between $\Prob$ and $\Rel$ by LLM.}
The number of parameters is based on the Hugging Face checkpoint (\emph{Params (B)}: total parameters, with language-only parameters \(N\) in parentheses).
Spearman $\rho$: rank correlation between $\Prob$ and $\Rel$ over held-out split.
Commonality analysis decomposes the pseudo-$\mathcal{R}^2$~\citep{efron1978reg} of the joint logistic model $\Prob + \Rel$ into a part shared by both scores ($C$) and parts unique to each: $U_{\Prob}=\mathcal{R}^2_{\Prob+\Rel}-\mathcal{R}^2_{\Rel}$, $U_{\Rel}=\mathcal{R}^2_{\Prob+\Rel}-\mathcal{R}^2_{\Prob}$, and $C=\mathcal{R}^2_{\Prob+\Rel}-U_{\Prob}-U_{\Rel}$.
The last column is the fraction of $\Rel$'s own explanatory power that $\Prob$ also carries.
Overlap rises with size (\Cref{tab:trends}): $\rho$, $C$ and absorption ratio $A_{\Rel}$ increase, while $U_{\Rel}$ shows no significant trend.
Brackets: 95\% cluster-bootstrap confidence intervals with $1{,}000$ resamples.}
\label{tab:commonality}
\end{table}

\begin{table*}[ht]
\centering
\begin{tabular}{@{}llccccccc@{}}
\toprule
Quantity & \makecell{Trend\\Slope per decade [95\% CI]}& $p$ & df & $\hat\tau_\text{fam}$ & $\hat\tau_\text{LLM}$ & \makecell{Family \\ share} & $I^2$ & $r^2$ \\
\midrule
\multicolumn{9}{@{}l}{\textbf{Performance}} \\
$\mathrm{AP}_{\Prob}$ & $+0.095\ [+0.078, +0.113]$ & $3.5 \times 10^{-11}$ & 25 & 0.014 & 0.029 & 18\% & 87\% & 0.82 \\
$\mathrm{AP}_{\Rel}$ & $+0.042\ [+0.030, +0.054]$ & $1.3 \times 10^{-7}$ & 25 & 0.026 & 0.016 & 73\% & 88\% & 0.59 \\
$\mathrm{AP}_{\Prob+\Rel}$ & $+0.061\ [+0.047, +0.074]$ & $1.3 \times 10^{-9}$ & 25 & 0.018 & 0.021 & 44\% & 88\% & 0.75 \\
$\Delta\mathrm{AP}_{\Rel}$ & $-0.035\ [-0.044, -0.026]$ & $4.9 \times 10^{-8}$ & 25 & 0.015 & 0.013 & 58\% & 83\% & 0.53 \\
$\mathrm{Rel\text{-}AP}_{\Rel}$ & $-0.011\ [-0.037, +0.014]$ & 0.373 & 25 & 0.069 & 0.028 & 86\% & 84\% & 0.01 \\
\midrule
\multicolumn{9}{@{}l}{\textbf{Overlap}} \\
Spearman $\rho$ & $+0.088\ [+0.067, +0.109]$ & $4.6 \times 10^{-9}$ & 25 & 0.033 & 0.028 & 59\% & 79\% & 0.72 \\
Shared $C$ & $+0.064\ [+0.049, +0.079]$ & $3.9 \times 10^{-9}$ & 25 & 0.019 & 0.024 & 37\% & 95\% & 0.71 \\
Unique $U_{\Rel}$ & $+0.010\ [-0.005, +0.026]$ & 0.168 & 25 & 0.031 & 0.020 & 70\% & 84\% & 0.11 \\
Unique $U_{\Prob}$ & $+0.050\ [+0.041, +0.058]$ & $1.1 \times 10^{-11}$ & 25 & 0.017 & 0.011 & 73\% & 87\% & 0.74 \\
$A_{\Rel}$ & $+0.164\ [+0.134, +0.195]$ & $3.7 \times 10^{-11}$ & 25 & 0.033 & 0.043 & 37\% & 73\% & 0.81 \\
\bottomrule
\end{tabular}
\caption{\textbf{Size trends of the per-LLM quantities.} 
Each row regresses one quantity (\Cref{tab:ap-by-model,tab:commonality}) on \(\log_{10} N\), the language-only parameter count, across 27 LLMs from six families; each is a three-level meta-regression with random intercepts for family and for LLM within family (\texttt{metafor::rma.mv};~\Cref{app:meta-regression}). 
\emph{Slope}: change per tenfold increase in \(N\). \(\hat\tau_\text{fam}\), \(\hat\tau_\text{LLM}\): typical deviation from the trend line between families and between LLMs within a family. 
\emph{Family share}: \(\hat\tau_\text{fam}^2/(\hat\tau_\text{fam}^2+\hat\tau_\text{LLM}^2)\). \(I^2\): share of the scatter about the trend that reflects real differences rather than sampling error. \(r^2\): share of between-LLM variation that size \(N\) accounts for (unweighted). As size grows, \(\Prob\) and \(\Rel\) rank arguments more alike and share more explanatory power, whereas \(\mathrm{Rel\text{-}AP}_{\Rel}\) and \(U_{\Rel}\) show no detectable trend; their CIs exclude declines steeper than \(0.037\) and \(0.005\) per decade.}
\label{tab:trends}
\end{table*}

\begin{table}[ht]
\centering
\begin{adjustbox}{max width=\textwidth, max totalheight=0.95\textheight}
\begin{tabular}{@{}lccp{0.52\linewidth}@{}}
\toprule
Bin & Total Params (B) & \makecell{Language-only\\Params $N$ (B)} & Models \\
\midrule
Small & $0.13$--$1.71$ & $0.10$--$1.61$ & \texttt{Gemma-3-270M}, \texttt{SmolLM2-135M}, \texttt{SmolLM2-360M}, \texttt{Qwen-2.5-0.5B}, \texttt{Gemma-3-1B}, \texttt{Llama-3.2-1B}, \texttt{OLMo-2-1B}, \texttt{Qwen-2.5-1.5B}, \texttt{SmolLM2-1.7B} \\
Medium & $3.09$--$12.19$ & $2.77$--$10.76$ & \texttt{Qwen-2.5-3B}, \texttt{Llama-3.2-3B}, \texttt{Gemma-3-4B}, \texttt{Phi-4-3.8B}, \texttt{Phi-3.5-3.8B}, \texttt{OLMo-2-7B}, \texttt{Qwen-2.5-7B}, \texttt{Llama-3.1-8B}, \texttt{Gemma-3-12B} \\
Large & $13.72$--$72.71$ & $12.69$--$70.21$ & \texttt{OLMo-2-13B}, \texttt{Qwen-2.5-14B}, \texttt{Phi-3-14B}, \texttt{Phi-4-14B}, \texttt{Gemma-3-27B}, \texttt{OLMo-2-32B}, \texttt{Qwen-2.5-32B}, \texttt{Llama-3.3-70B}, \texttt{Qwen-2.5-72B} \\
\bottomrule
\end{tabular}
\end{adjustbox}
\caption{\textbf{LLM size bins.} The 27 LLMs sorted by \underline{language-only parameter} count $N$ (excludes vision encoder, input embedding and output head) and cut into three groups of 9.}
\label{tab:size-bins}
\end{table}

\begin{table}[ht]
\centering
\begin{tabular}{@{}lcccl@{}}
\toprule
 & Small LLMs & Medium LLMs & Large LLMs & Trend \\
Quantity & {\footnotesize $N$: $0.10$--$1.61$B} & {\footnotesize $N$: $2.77$--$10.76$B} & {\footnotesize $N$: $12.69$--$70.21$B} & {\footnotesize slope per decade} \\
\midrule
\multicolumn{5}{@{}l}{\textbf{Performance}} \\
$\mathrm{AP}_{\Prob}$ & $0.67\ [0.63, 0.71]$ & $0.77\ [0.73, 0.81]$ & $0.83\ [0.80, 0.86]$ & $+0.095^{*}$ \\
$\mathrm{AP}_{\Rel}$ & $0.78\ [0.74, 0.82]$ & $0.84\ [0.81, 0.86]$ & $0.85\ [0.83, 0.88]$ & $+0.042^{*}$ \\
$\mathrm{AP}_{\Prob+\Rel}$ & $0.79\ [0.75, 0.83]$ & $0.86\ [0.84, 0.89]$ & $0.89\ [0.88, 0.91]$ & $+0.061^{*}$ \\
$\Delta\mathrm{AP}_{\Rel}$ & $0.12\ [0.11, 0.13]$ & $0.09\ [0.07, 0.11]$ & $0.06\ [0.04, 0.08]$ & $-0.035^{*}$ \\
$\text{Rel-AP}_{\Rel}$ & $0.37\ [0.31, 0.43]$ & $0.39\ [0.34, 0.44]$ & $0.37\ [0.30, 0.44]$ & $-0.011$ \\
\midrule
\multicolumn{5}{@{}l}{\textbf{Overlap}} \\
Spearman $\rho$ & $0.23\ [0.18, 0.29]$ & $0.34\ [0.30, 0.38]$ & $0.39\ [0.35, 0.43]$ & $+0.088^{*}$ \\
Shared $C$ & $0.05\ [0.02, 0.07]$ & $0.12\ [0.09, 0.15]$ & $0.16\ [0.13, 0.19]$ & $+0.064^{*}$ \\
Unique $U_{\Rel}$ & $0.14\ [0.10, 0.17]$ & $0.16\ [0.13, 0.18]$ & $0.16\ [0.13, 0.19]$ & $+0.010$ \\
Unique $U_{\Prob}$ & $0.03\ [0.01, 0.04]$ & $0.07\ [0.05, 0.09]$ & $0.11\ [0.08, 0.13]$ & $+0.050^{*}$ \\
$A_{\Rel}$ & $0.23\ [0.17, 0.30]$ & $0.42\ [0.35, 0.48]$ & $0.50\ [0.44, 0.56]$ & $+0.164^{*}$ \\
\bottomrule
\end{tabular}
\caption{\textbf{Aggregates of performance and overlap by parameter count bin.} Each column averages metrics over the 9 LLMs in a bin, i.e.\ \Cref{tab:ap-by-model,tab:commonality} for that bin. The bins are equal-count terciles of the \underline{language-only parameter} count $N$ (\Cref{tab:size-bins}); the headers give each bin's range in $N$. Brackets are 95\% $t$-intervals across the 9 LLMs. \emph{Trend}: the slope per decade of $N$ over all 27 LLMs, from \Cref{tab:trends}.  
Note: $^{*}$ marks $p<0.05$.
Refer to~\Cref{app:meta-regression} for the detailed methodology.}
\label{tab:overview-by-tercile}
\end{table}

\begin{table*}[ht]
\centering
\begin{adjustbox}{max width=\textwidth, max totalheight=0.95\textheight}
\begin{tabular}{@{}lcccccccccc@{}}
\toprule
& \multicolumn{5}{c}{Language-only parameter \(N\) slope} & \multicolumn{5}{c}{Attribute coefficient} \\
\cmidrule(lr){2-6}\cmidrule(lr){7-11}
Model & Estimate [95\% CI] & $p$ & df & $p_\text{CR2}$ & $\text{df}_\text{CR2}$ & Estimate [95\% CI] & $p$ & df & $p_\text{CR2}$ & $\text{df}_\text{CR2}$ \\
\midrule
$\log_{10} N$ & $+0.164\ [+0.134, +0.195]$ & $3.7 \times 10^{-11}$ & 25 & $2.4 \times 10^{-5}$ & 3.7 & --- & --- & --- & --- & --- \\
$\log_{10} N + \log_{10}|\mathcal{V}|$ & $+0.164\ [+0.138, +0.190]$ & $2.1 \times 10^{-12}$ & 24 & $7.4 \times 10^{-5}$ & 3.6 & $+0.040\ [+0.014, +0.067]$ & 0.004 & 24 & 0.208 & 1.6 \\
$\log_{10} N + \log_{10}(d_\text{model}/n_\text{layer})$ & $+0.153\ [+0.112, +0.195]$ & $6.6 \times 10^{-8}$ & 24 & 0.002 & 3.0 & $+0.014\ [-0.021, +0.050]$ & 0.408 & 24 & 0.307 & 3.3 \\
\bottomrule
\end{tabular}
\end{adjustbox}
\caption{\textbf{Trend of \(A_{\Rel}\) with vocabulary or aspect ratio added.} Each row is a three-level meta-regression of \(A_{\Rel}\) across 27 LLMs on the listed predictors, with random intercepts for family and for LLM within family, and squared bootstrap SEs as known sampling variances. 
The first row is the \(A_{\Rel}\) row of \Cref{tab:trends}; the second and third add standardized \(\log_{10}\lvert V\rvert\) or \(\log_{10}(d_\text{model}/n_\text{layer})\). \emph{Language-only parameter slope}: change in \(A_{\Rel}\) per tenfold increase in \(N\).
\emph{Attribute coefficient}: change in \(A_{\Rel}\) per standard deviation of the feature. 
 \(p\): \(t\)-test with standard errors from the fitted meta-regression, which assumes normally distributed family- and LLM-level deviations (containment df). \(p_\text{CR2}\): the same test with cluster-robust (CR2) standard errors estimated from the residuals of the six families, without that assumption (Satterthwaite df). 
 Estimates and 95\% CIs come from REML fits. Refer to~\Cref{app:meta-regression} for details on the fits.}
\label{tab:size-features}
\end{table*}

\begin{table}
\centering
\begin{adjustbox}{width=\textwidth}
\begin{tabular}{@{}llrccccccc@{}}
\toprule
Family & Model & Params (B) & $k=1$ & $k=3$ & $k=5$ & $k=10$ & $k=20$ & $k=35$ & $k=50$ \\
\midrule
\multirow{5}{*}{Gemma-3} & \texttt{Gemma-3-270M} & $0.27$ ($0.10$) & $0.66\ [0.62, 0.69]$ & $0.70\ [0.67, 0.73]$ & $0.70\ [0.67, 0.73]$ & $0.71\ [0.68, 0.74]$ & $0.72\ [0.69, 0.75]$ & $0.72\ [0.69, 0.75]$ & $0.72\ [0.69, 0.75]$ \\
 & \texttt{Gemma-3-1B} & $1.00$ ($0.70$) & $0.67\ [0.63, 0.70]$ & $0.71\ [0.68, 0.74]$ & $0.73\ [0.70, 0.76]$ & $0.74\ [0.72, 0.77]$ & $0.74\ [0.71, 0.77]$ & $0.74\ [0.71, 0.77]$ & $0.74\ [0.71, 0.77]$ \\
 & \texttt{Gemma-3-4B} & $4.30$ ($3.21$) & $0.70\ [0.66, 0.73]$ & $0.76\ [0.73, 0.79]$ & $0.78\ [0.75, 0.80]$ & $0.79\ [0.76, 0.81]$ & $0.78\ [0.76, 0.81]$ & $0.79\ [0.76, 0.81]$ & $0.79\ [0.76, 0.81]$ \\
 & \texttt{Gemma-3-12B} & $12.19$ ($10.76$) & $0.73\ [0.70, 0.76]$ & $0.78\ [0.75, 0.81]$ & $0.81\ [0.78, 0.83]$ & $0.82\ [0.80, 0.84]$ & $0.83\ [0.80, 0.85]$ & $0.82\ [0.80, 0.84]$ & $0.82\ [0.80, 0.84]$ \\
 & \texttt{Gemma-3-27B} & $27.43$ ($25.60$) & $0.77\ [0.74, 0.80]$ & $0.80\ [0.78, 0.83]$ & $0.81\ [0.78, 0.83]$ & $0.81\ [0.79, 0.84]$ & $0.82\ [0.79, 0.84]$ & $0.81\ [0.79, 0.83]$ & $0.81\ [0.79, 0.83]$ \\
\addlinespace
\multirow{4}{*}{Llama-3.x} & \texttt{Llama-3.2-1B} & $1.24$ ($0.97$) & $0.76\ [0.73, 0.79]$ & $0.80\ [0.78, 0.83]$ & $0.81\ [0.79, 0.84]$ & $0.83\ [0.81, 0.85]$ & $0.83\ [0.81, 0.86]$ & $0.84\ [0.82, 0.86]$ & $0.84\ [0.81, 0.86]$ \\
 & \texttt{Llama-3.2-3B} & $3.21$ ($2.82$) & $0.77\ [0.74, 0.80]$ & $0.82\ [0.80, 0.85]$ & $0.83\ [0.81, 0.86]$ & $0.85\ [0.82, 0.87]$ & $0.86\ [0.83, 0.88]$ & $0.86\ [0.84, 0.88]$ & $0.86\ [0.84, 0.88]$ \\
 & \texttt{Llama-3.1-8B} & $8.03$ ($6.98$) & $0.80\ [0.78, 0.83]$ & $0.84\ [0.82, 0.86]$ & $0.85\ [0.83, 0.87]$ & $0.87\ [0.85, 0.89]$ & $0.88\ [0.86, 0.90]$ & $0.88\ [0.86, 0.90]$ & $0.88\ [0.86, 0.90]$ \\
 & \texttt{Llama-3.3-70B} & $70.55$ ($68.45$) & $0.80\ [0.78, 0.83]$ & $0.84\ [0.82, 0.86]$ & $0.86\ [0.83, 0.88]$ & $0.87\ [0.85, 0.89]$ & $0.87\ [0.85, 0.89]$ & $0.88\ [0.86, 0.90]$ & $0.88\ [0.86, 0.90]$ \\
\addlinespace
\multirow{4}{*}{OLMo-2} & \texttt{OLMo-2-1B} & $1.48$ ($1.07$) & $0.75\ [0.72, 0.78]$ & $0.80\ [0.77, 0.82]$ & $0.80\ [0.78, 0.83]$ & $0.82\ [0.80, 0.85]$ & $0.83\ [0.80, 0.85]$ & $0.83\ [0.81, 0.85]$ & $0.83\ [0.81, 0.85]$ \\
 & \texttt{OLMo-2-7B} & $7.30$ ($6.48$) & $0.79\ [0.76, 0.81]$ & $0.84\ [0.81, 0.86]$ & $0.85\ [0.83, 0.87]$ & $0.86\ [0.84, 0.88]$ & $0.87\ [0.85, 0.89]$ & $0.87\ [0.85, 0.89]$ & $0.87\ [0.85, 0.89]$ \\
 & \texttt{OLMo-2-13B} & $13.72$ ($12.69$) & $0.78\ [0.75, 0.81]$ & $0.83\ [0.81, 0.85]$ & $0.84\ [0.82, 0.87]$ & $0.85\ [0.83, 0.88]$ & $0.86\ [0.84, 0.88]$ & $0.86\ [0.84, 0.88]$ & $0.86\ [0.84, 0.88]$ \\
 & \texttt{OLMo-2-32B} & $32.23$ ($31.21$) & $0.82\ [0.79, 0.84]$ & $0.85\ [0.83, 0.87]$ & $0.87\ [0.84, 0.89]$ & $0.88\ [0.86, 0.90]$ & $0.88\ [0.87, 0.90]$ & $0.89\ [0.87, 0.90]$ & $0.89\ [0.87, 0.90]$ \\
\addlinespace
\multirow{4}{*}{Phi-3/4} & \texttt{Phi-3.5-3.8B} & $3.82$ ($3.62$) & $0.74\ [0.71, 0.77]$ & $0.77\ [0.75, 0.80]$ & $0.78\ [0.76, 0.81]$ & $0.80\ [0.78, 0.82]$ & $0.80\ [0.77, 0.82]$ & $0.80\ [0.78, 0.83]$ & $0.80\ [0.78, 0.83]$ \\
 & \texttt{Phi-4-3.8B} & $3.84$ ($3.22$) & $0.75\ [0.72, 0.78]$ & $0.79\ [0.77, 0.82]$ & $0.81\ [0.79, 0.84]$ & $0.84\ [0.82, 0.86]$ & $0.85\ [0.82, 0.87]$ & $0.85\ [0.83, 0.87]$ & $0.85\ [0.83, 0.87]$ \\
 & \texttt{Phi-3-14B} & $13.96$ ($13.63$) & $0.77\ [0.75, 0.80]$ & $0.83\ [0.80, 0.85]$ & $0.84\ [0.82, 0.86]$ & $0.85\ [0.83, 0.87]$ & $0.86\ [0.84, 0.88]$ & $0.86\ [0.85, 0.88]$ & $0.87\ [0.85, 0.89]$ \\
 & \texttt{Phi-4-14B} & $14.66$ ($13.63$) & $0.81\ [0.78, 0.84]$ & $0.85\ [0.83, 0.87]$ & $0.86\ [0.84, 0.88]$ & $0.88\ [0.86, 0.90]$ & $0.88\ [0.86, 0.90]$ & $0.89\ [0.87, 0.91]$ & $0.89\ [0.87, 0.91]$ \\
\addlinespace
\multirow{7}{*}{Qwen-2.5} & \texttt{Qwen-2.5-0.5B} & $0.49$ ($0.36$) & $0.69\ [0.66, 0.72]$ & $0.72\ [0.70, 0.75]$ & $0.73\ [0.70, 0.75]$ & $0.74\ [0.72, 0.77]$ & $0.74\ [0.72, 0.77]$ & $0.75\ [0.72, 0.77]$ & $0.75\ [0.72, 0.78]$ \\
 & \texttt{Qwen-2.5-1.5B} & $1.54$ ($1.31$) & $0.69\ [0.66, 0.72]$ & $0.76\ [0.73, 0.79]$ & $0.78\ [0.75, 0.81]$ & $0.80\ [0.77, 0.82]$ & $0.80\ [0.78, 0.83]$ & $0.81\ [0.78, 0.83]$ & $0.81\ [0.78, 0.83]$ \\
 & \texttt{Qwen-2.5-3B} & $3.09$ ($2.77$) & $0.74\ [0.71, 0.77]$ & $0.79\ [0.76, 0.81]$ & $0.80\ [0.77, 0.82]$ & $0.82\ [0.79, 0.84]$ & $0.82\ [0.79, 0.84]$ & $0.82\ [0.80, 0.84]$ & $0.82\ [0.80, 0.84]$ \\
 & \texttt{Qwen-2.5-7B} & $7.62$ ($6.53$) & $0.73\ [0.70, 0.76]$ & $0.78\ [0.76, 0.81]$ & $0.80\ [0.77, 0.82]$ & $0.81\ [0.78, 0.83]$ & $0.81\ [0.79, 0.84]$ & $0.82\ [0.79, 0.84]$ & $0.82\ [0.79, 0.84]$ \\
 & \texttt{Qwen-2.5-14B} & $14.77$ ($13.21$) & $0.74\ [0.71, 0.77]$ & $0.79\ [0.76, 0.81]$ & $0.80\ [0.77, 0.82]$ & $0.82\ [0.80, 0.84]$ & $0.82\ [0.80, 0.84]$ & $0.82\ [0.80, 0.84]$ & $0.82\ [0.80, 0.84]$ \\
 & \texttt{Qwen-2.5-32B} & $32.76$ ($31.21$) & $0.74\ [0.71, 0.77]$ & $0.78\ [0.75, 0.81]$ & $0.80\ [0.77, 0.83]$ & $0.82\ [0.79, 0.84]$ & $0.82\ [0.80, 0.85]$ & $0.82\ [0.80, 0.85]$ & $0.82\ [0.80, 0.85]$ \\
 & \texttt{Qwen-2.5-72B} & $72.71$ ($70.21$) & $0.77\ [0.74, 0.80]$ & $0.81\ [0.79, 0.84]$ & $0.83\ [0.81, 0.85]$ & $0.85\ [0.82, 0.87]$ & $0.85\ [0.83, 0.87]$ & $0.85\ [0.83, 0.87]$ & $0.86\ [0.84, 0.88]$ \\
\addlinespace
\multirow{3}{*}{SmolLM2} & \texttt{SmolLM2-135M} & $0.13$ ($0.11$) & $0.66\ [0.63, 0.69]$ & $0.69\ [0.66, 0.72]$ & $0.69\ [0.66, 0.72]$ & $0.71\ [0.68, 0.74]$ & $0.72\ [0.69, 0.74]$ & $0.72\ [0.69, 0.74]$ & $0.72\ [0.69, 0.75]$ \\
 & \texttt{SmolLM2-360M} & $0.36$ ($0.31$) & $0.72\ [0.69, 0.75]$ & $0.75\ [0.72, 0.78]$ & $0.75\ [0.73, 0.78]$ & $0.76\ [0.74, 0.79]$ & $0.77\ [0.74, 0.79]$ & $0.77\ [0.74, 0.79]$ & $0.77\ [0.74, 0.80]$ \\
 & \texttt{SmolLM2-1.7B} & $1.71$ ($1.61$) & $0.75\ [0.73, 0.78]$ & $0.80\ [0.77, 0.83]$ & $0.82\ [0.79, 0.84]$ & $0.83\ [0.80, 0.85]$ & $0.83\ [0.81, 0.85]$ & $0.84\ [0.82, 0.86]$ & $0.84\ [0.82, 0.86]$ \\
\bottomrule
\end{tabular}
\end{adjustbox}
\caption{\textbf{$\mathrm{AP}_{\Rel}$ by number of sampled alternatives} (sensitivity analysis). Each column recomputes $\Rel$ with the mean over the $k$ sampled alternatives $\mathcal{S}$ (a uniform random subset); $k=50$ is $\mathrm{AP}_{\Rel}$ in \Cref{tab:ap-by-model}. Arguments whose relation has fewer than $k$ alternatives use all of them. The number of parameters is based on the Hugging Face checkpoint (\emph{Params (B)}: total checkpoint parameters, with language-only parameters \(N\) in parentheses). Brackets are 95\% confidence intervals from \(1{,}000\) cluster-bootstrap resamples.}
\label{tab:ap-r-null-samples}
\end{table}

\begin{table}
\centering
\begin{adjustbox}{max width=\textwidth}
\begin{tabular}{@{}llrcccccc@{}}
\toprule
Family & Model & Params (B) & $k=1$ & $k=3$ & $k=5$ & $k=10$ & $k=20$ & $k=35$\\
\midrule
\multirow{5}{*}{Gemma-3} & \texttt{Gemma-3-270M} & $0.27$ ($0.10$) & $0.70\ [0.66, 0.73]$ & $0.84\ [0.82, 0.86]$ & $0.89\ [0.87, 0.91]$ & $0.93\ [0.91, 0.94]$ & $0.97\ [0.96, 0.98]$ & $0.99\ [0.98, 0.99]$ \\
 & \texttt{Gemma-3-1B} & $1.00$ ($0.70$) & $0.62\ [0.58, 0.66]$ & $0.79\ [0.76, 0.82]$ & $0.86\ [0.83, 0.88]$ & $0.91\ [0.90, 0.93]$ & $0.96\ [0.95, 0.97]$ & $0.98\ [0.97, 0.99]$ \\
 & \texttt{Gemma-3-4B} & $4.30$ ($3.21$) & $0.64\ [0.60, 0.67]$ & $0.78\ [0.76, 0.81]$ & $0.86\ [0.84, 0.88]$ & $0.92\ [0.91, 0.94]$ & $0.96\ [0.95, 0.97]$ & $0.99\ [0.98, 0.99]$ \\
 & \texttt{Gemma-3-12B} & $12.19$ ($10.76$) & $0.64\ [0.60, 0.67]$ & $0.80\ [0.78, 0.83]$ & $0.87\ [0.85, 0.89]$ & $0.94\ [0.92, 0.95]$ & $0.97\ [0.97, 0.98]$ & $0.99\ [0.99, 0.99]$ \\
 & \texttt{Gemma-3-27B} & $27.43$ ($25.60$) & $0.66\ [0.63, 0.69]$ & $0.77\ [0.74, 0.79]$ & $0.81\ [0.78, 0.83]$ & $0.87\ [0.84, 0.89]$ & $0.93\ [0.92, 0.95]$ & $0.97\ [0.96, 0.98]$ \\
\addlinespace
\multirow{4}{*}{Llama-3.x} & \texttt{Llama-3.2-1B} & $1.24$ ($0.97$) & $0.74\ [0.71, 0.77]$ & $0.87\ [0.85, 0.89]$ & $0.91\ [0.90, 0.93]$ & $0.96\ [0.95, 0.96]$ & $0.98\ [0.98, 0.99]$ & $0.99\ [0.99, 1.00]$ \\
 & \texttt{Llama-3.2-3B} & $3.21$ ($2.82$) & $0.77\ [0.75, 0.80]$ & $0.89\ [0.87, 0.90]$ & $0.92\ [0.91, 0.93]$ & $0.96\ [0.95, 0.96]$ & $0.98\ [0.97, 0.99]$ & $0.99\ [0.99, 1.00]$ \\
 & \texttt{Llama-3.1-8B} & $8.03$ ($6.98$) & $0.76\ [0.73, 0.79]$ & $0.87\ [0.85, 0.89]$ & $0.91\ [0.90, 0.93]$ & $0.95\ [0.94, 0.96]$ & $0.98\ [0.97, 0.98]$ & $0.99\ [0.99, 1.00]$ \\
 & \texttt{Llama-3.3-70B} & $70.55$ ($68.45$) & $0.72\ [0.69, 0.75]$ & $0.84\ [0.82, 0.86]$ & $0.89\ [0.88, 0.91]$ & $0.94\ [0.93, 0.95]$ & $0.97\ [0.96, 0.98]$ & $0.99\ [0.98, 0.99]$ \\
\addlinespace
\multirow{4}{*}{OLMo-2} & \texttt{OLMo-2-1B} & $1.48$ ($1.07$) & $0.72\ [0.69, 0.75]$ & $0.87\ [0.85, 0.89]$ & $0.91\ [0.89, 0.92]$ & $0.95\ [0.94, 0.96]$ & $0.98\ [0.98, 0.99]$ & $0.99\ [0.99, 1.00]$ \\
 & \texttt{OLMo-2-7B} & $7.30$ ($6.48$) & $0.75\ [0.72, 0.77]$ & $0.87\ [0.85, 0.89]$ & $0.92\ [0.90, 0.93]$ & $0.95\ [0.94, 0.96]$ & $0.98\ [0.98, 0.98]$ & $0.99\ [0.99, 1.00]$ \\
 & \texttt{OLMo-2-13B} & $13.72$ ($12.69$) & $0.71\ [0.67, 0.74]$ & $0.86\ [0.84, 0.88]$ & $0.90\ [0.88, 0.92]$ & $0.94\ [0.93, 0.95]$ & $0.97\ [0.96, 0.98]$ & $0.99\ [0.99, 0.99]$ \\
 & \texttt{OLMo-2-32B} & $32.23$ ($31.21$) & $0.76\ [0.73, 0.78]$ & $0.86\ [0.84, 0.88]$ & $0.91\ [0.89, 0.92]$ & $0.95\ [0.94, 0.96]$ & $0.97\ [0.96, 0.98]$ & $0.99\ [0.98, 0.99]$ \\
\addlinespace
\multirow{4}{*}{Phi-3/4} & \texttt{Phi-3.5-3.8B} & $3.82$ ($3.62$) & $0.75\ [0.72, 0.78]$ & $0.87\ [0.85, 0.88]$ & $0.91\ [0.89, 0.92]$ & $0.95\ [0.94, 0.96]$ & $0.98\ [0.98, 0.98]$ & $0.99\ [0.99, 1.00]$ \\
 & \texttt{Phi-4-3.8B} & $3.84$ ($3.22$) & $0.75\ [0.72, 0.78]$ & $0.87\ [0.85, 0.88]$ & $0.92\ [0.90, 0.93]$ & $0.96\ [0.95, 0.97]$ & $0.98\ [0.98, 0.99]$ & $1.00\ [0.99, 1.00]$ \\
 & \texttt{Phi-3-14B} & $13.96$ ($13.63$) & $0.76\ [0.74, 0.79]$ & $0.90\ [0.88, 0.91]$ & $0.94\ [0.93, 0.95]$ & $0.97\ [0.96, 0.97]$ & $0.99\ [0.98, 0.99]$ & $1.00\ [1.00, 1.00]$ \\
 & \texttt{Phi-4-14B} & $14.66$ ($13.63$) & $0.77\ [0.74, 0.80]$ & $0.88\ [0.87, 0.90]$ & $0.92\ [0.91, 0.94]$ & $0.96\ [0.95, 0.97]$ & $0.98\ [0.98, 0.99]$ & $1.00\ [0.99, 1.00]$ \\
\addlinespace
\multirow{7}{*}{Qwen-2.5} & \texttt{Qwen-2.5-0.5B} & $0.49$ ($0.36$) & $0.69\ [0.65, 0.73]$ & $0.85\ [0.82, 0.87]$ & $0.90\ [0.88, 0.91]$ & $0.94\ [0.93, 0.96]$ & $0.98\ [0.97, 0.98]$ & $0.99\ [0.99, 1.00]$ \\
 & \texttt{Qwen-2.5-1.5B} & $1.54$ ($1.31$) & $0.69\ [0.65, 0.73]$ & $0.87\ [0.85, 0.89]$ & $0.92\ [0.91, 0.94]$ & $0.96\ [0.95, 0.97]$ & $0.98\ [0.98, 0.99]$ & $0.99\ [0.99, 1.00]$ \\
 & \texttt{Qwen-2.5-3B} & $3.09$ ($2.77$) & $0.70\ [0.67, 0.73]$ & $0.85\ [0.83, 0.87]$ & $0.90\ [0.89, 0.92]$ & $0.94\ [0.93, 0.96]$ & $0.98\ [0.97, 0.98]$ & $0.99\ [0.99, 0.99]$ \\
 & \texttt{Qwen-2.5-7B} & $7.62$ ($6.53$) & $0.70\ [0.67, 0.73]$ & $0.85\ [0.83, 0.87]$ & $0.90\ [0.89, 0.92]$ & $0.95\ [0.94, 0.96]$ & $0.98\ [0.97, 0.98]$ & $0.99\ [0.99, 1.00]$ \\
 & \texttt{Qwen-2.5-14B} & $14.77$ ($13.21$) & $0.67\ [0.63, 0.70]$ & $0.84\ [0.82, 0.86]$ & $0.89\ [0.87, 0.90]$ & $0.94\ [0.93, 0.95]$ & $0.97\ [0.96, 0.98]$ & $0.99\ [0.98, 0.99]$ \\
 & \texttt{Qwen-2.5-32B} & $32.76$ ($31.21$) & $0.70\ [0.66, 0.73]$ & $0.84\ [0.82, 0.86]$ & $0.89\ [0.87, 0.91]$ & $0.94\ [0.93, 0.95]$ & $0.97\ [0.96, 0.98]$ & $0.99\ [0.98, 0.99]$ \\
 & \texttt{Qwen-2.5-72B} & $72.71$ ($70.21$) & $0.71\ [0.68, 0.74]$ & $0.85\ [0.83, 0.87]$ & $0.90\ [0.88, 0.91]$ & $0.94\ [0.93, 0.95]$ & $0.97\ [0.96, 0.98]$ & $0.99\ [0.99, 0.99]$ \\
\addlinespace
\multirow{3}{*}{SmolLM2} & \texttt{SmolLM2-135M} & $0.13$ ($0.11$) & $0.73\ [0.69, 0.76]$ & $0.84\ [0.82, 0.87]$ & $0.89\ [0.87, 0.91]$ & $0.95\ [0.93, 0.96]$ & $0.98\ [0.97, 0.98]$ & $0.99\ [0.99, 0.99]$ \\
 & \texttt{SmolLM2-360M} & $0.36$ ($0.31$) & $0.73\ [0.70, 0.76]$ & $0.86\ [0.84, 0.88]$ & $0.91\ [0.90, 0.93]$ & $0.95\ [0.94, 0.96]$ & $0.98\ [0.97, 0.98]$ & $0.99\ [0.99, 0.99]$ \\
 & \texttt{SmolLM2-1.7B} & $1.71$ ($1.61$) & $0.72\ [0.69, 0.76]$ & $0.87\ [0.85, 0.89]$ & $0.92\ [0.90, 0.93]$ & $0.95\ [0.94, 0.96]$ & $0.98\ [0.97, 0.98]$ & $0.99\ [0.99, 1.00]$ \\
\bottomrule
\end{tabular}
\end{adjustbox}
\caption{\textbf{Rank agreement between $\Rel$ from $k$ sampled alternatives and \(\Rel\) from $k=50$} (sensitivity analysis). Arguments whose relation has fewer than $k$ alternatives use all of them. The number of parameters is based on the Hugging Face checkpoint (\emph{Params (B)}: total checkpoint parameters, with language-only parameters \(N\) in parentheses). Brackets are 95\% percentile intervals from \(1{,}000\) cluster-bootstrap resamples.}
\label{tab:rho-r-null-samples}
\end{table}

\begin{table*}
\centering
\begin{adjustbox}{max width=\textwidth}
\begin{tabular}{@{}llcccccccccccccccc@{}}
\toprule
 &  & author & capital & capital of & color & composer & country & director & father & genre & mother & occupation & place of birth & producer & religion & screenwriter & sport \\

Family & Model & \footnotesize $n{=}120$ & \footnotesize $n{=}89$ & \footnotesize $n{=}78$ & \footnotesize $n{=}22$ & \footnotesize $n{=}130$ & \footnotesize $n{=}40$ & \footnotesize $n{=}126$ & \footnotesize $n{=}113$ & \footnotesize $n{=}121$ & \footnotesize $n{=}79$ & \footnotesize $n{=}82$ & \footnotesize $n{=}122$ & \footnotesize $n{=}129$ & \footnotesize $n{=}68$ & \footnotesize $n{=}138$ & \footnotesize $n{=}77$ \\
\midrule
\multirow{5}{*}{Gemma-3} & \texttt{Gemma-3-270M} & $0.48$ & $0.89$ & $0.82$ & $0.79$ & $0.58$ & $0.78$ & $0.50$ & $0.76$ & $0.56$ & $0.72$ & $0.42$ & $0.62$ & $0.51$ & $0.61$ & $0.53$ & $0.54$ \\
 & \texttt{Gemma-3-1B} & $0.61$ & $0.91$ & $0.79$ & $0.71$ & $0.59$ & $0.89$ & $0.55$ & $0.76$ & $0.68$ & $0.77$ & $0.47$ & $0.67$ & $0.59$ & $0.60$ & $0.59$ & $0.67$ \\
 & \texttt{Gemma-3-4B} & $0.77$ & $0.97$ & $0.80$ & $0.98$ & $0.70$ & $0.93$ & $0.69$ & $0.88$ & $0.69$ & $0.89$ & $0.71$ & $0.81$ & $0.58$ & $0.66$ & $0.66$ & $0.75$ \\
 & \texttt{Gemma-3-12B} & $0.88$ & $0.98$ & $0.82$ & $0.96$ & $0.75$ & $0.96$ & $0.77$ & $0.91$ & $0.70$ & $0.95$ & $0.74$ & $0.85$ & $0.68$ & $0.66$ & $0.70$ & $0.87$ \\
 & \texttt{Gemma-3-27B} & $0.89$ & $0.98$ & $0.82$ & $0.99$ & $0.82$ & $0.94$ & $0.82$ & $0.94$ & $0.74$ & $0.94$ & $0.70$ & $0.86$ & $0.71$ & $0.78$ & $0.77$ & $0.82$ \\
\addlinespace
\multirow{4}{*}{Llama-3.x} & \texttt{Llama-3.2-1B} & $0.70$ & $0.95$ & $0.75$ & $0.69$ & $0.63$ & $0.95$ & $0.66$ & $0.83$ & $0.66$ & $0.83$ & $0.53$ & $0.76$ & $0.61$ & $0.71$ & $0.61$ & $0.70$ \\
 & \texttt{Llama-3.2-3B} & $0.84$ & $0.97$ & $0.84$ & $0.86$ & $0.74$ & $0.94$ & $0.74$ & $0.92$ & $0.72$ & $0.93$ & $0.77$ & $0.84$ & $0.71$ & $0.66$ & $0.70$ & $0.74$ \\
 & \texttt{Llama-3.1-8B} & $0.89$ & $0.98$ & $0.82$ & $0.95$ & $0.81$ & $0.97$ & $0.82$ & $0.95$ & $0.73$ & $0.95$ & $0.72$ & $0.88$ & $0.72$ & $0.72$ & $0.78$ & $0.86$ \\
 & \texttt{Llama-3.3-70B} & $0.93$ & $0.99$ & $0.91$ & $0.96$ & $0.88$ & $0.97$ & $0.90$ & $0.96$ & $0.80$ & $0.96$ & $0.63$ & $0.94$ & $0.84$ & $0.72$ & $0.84$ & $0.82$ \\
\addlinespace
\multirow{4}{*}{OLMo-2} & \texttt{OLMo-2-1B} & $0.72$ & $0.94$ & $0.79$ & $0.58$ & $0.65$ & $0.93$ & $0.65$ & $0.85$ & $0.72$ & $0.85$ & $0.63$ & $0.70$ & $0.61$ & $0.69$ & $0.66$ & $0.78$ \\
 & \texttt{OLMo-2-7B} & $0.86$ & $0.97$ & $0.88$ & $0.86$ & $0.71$ & $0.98$ & $0.77$ & $0.88$ & $0.78$ & $0.94$ & $0.71$ & $0.76$ & $0.72$ & $0.70$ & $0.71$ & $0.84$ \\
 & \texttt{OLMo-2-13B} & $0.92$ & $0.97$ & $0.77$ & $0.96$ & $0.78$ & $0.99$ & $0.80$ & $0.90$ & $0.80$ & $0.91$ & $0.68$ & $0.80$ & $0.75$ & $0.76$ & $0.79$ & $0.80$ \\
 & \texttt{OLMo-2-32B} & $0.90$ & $0.99$ & $0.90$ & $0.94$ & $0.80$ & $0.98$ & $0.87$ & $0.96$ & $0.82$ & $0.96$ & $0.82$ & $0.87$ & $0.79$ & $0.76$ & $0.78$ & $0.87$ \\
\addlinespace
\multirow{4}{*}{Phi-3/4} & \texttt{Phi-3.5-3.8B} & $0.72$ & $0.88$ & $0.77$ & $0.78$ & $0.64$ & $0.84$ & $0.66$ & $0.69$ & $0.70$ & $0.72$ & $0.46$ & $0.73$ & $0.59$ & $0.66$ & $0.55$ & $0.71$ \\
 & \texttt{Phi-4-3.8B} & $0.78$ & $0.98$ & $0.88$ & $0.89$ & $0.68$ & $0.98$ & $0.66$ & $0.87$ & $0.74$ & $0.84$ & $0.53$ & $0.75$ & $0.65$ & $0.68$ & $0.68$ & $0.87$ \\
 & \texttt{Phi-3-14B} & $0.85$ & $0.98$ & $0.80$ & $0.95$ & $0.67$ & $0.96$ & $0.76$ & $0.83$ & $0.69$ & $0.87$ & $0.62$ & $0.85$ & $0.72$ & $0.70$ & $0.69$ & $0.70$ \\
 & \texttt{Phi-4-14B} & $0.89$ & $0.98$ & $0.86$ & $0.97$ & $0.81$ & $0.96$ & $0.83$ & $0.94$ & $0.78$ & $0.95$ & $0.77$ & $0.84$ & $0.74$ & $0.70$ & $0.78$ & $0.87$ \\
\addlinespace
\multirow{7}{*}{Qwen-2.5} & \texttt{Qwen-2.5-0.5B} & $0.55$ & $0.86$ & $0.79$ & $0.85$ & $0.57$ & $0.78$ & $0.52$ & $0.73$ & $0.58$ & $0.76$ & $0.41$ & $0.61$ & $0.54$ & $0.61$ & $0.58$ & $0.66$ \\
 & \texttt{Qwen-2.5-1.5B} & $0.69$ & $0.95$ & $0.77$ & $0.83$ & $0.58$ & $0.88$ & $0.60$ & $0.79$ & $0.68$ & $0.79$ & $0.45$ & $0.74$ & $0.60$ & $0.63$ & $0.59$ & $0.82$ \\
 & \texttt{Qwen-2.5-3B} & $0.78$ & $0.96$ & $0.83$ & $0.91$ & $0.66$ & $0.97$ & $0.68$ & $0.87$ & $0.70$ & $0.92$ & $0.76$ & $0.78$ & $0.59$ & $0.78$ & $0.69$ & $0.80$ \\
 & \texttt{Qwen-2.5-7B} & $0.82$ & $0.98$ & $0.79$ & $0.92$ & $0.72$ & $0.94$ & $0.72$ & $0.89$ & $0.72$ & $0.92$ & $0.77$ & $0.78$ & $0.61$ & $0.73$ & $0.68$ & $0.80$ \\
 & \texttt{Qwen-2.5-14B} & $0.83$ & $0.96$ & $0.79$ & $0.97$ & $0.78$ & $0.96$ & $0.80$ & $0.90$ & $0.76$ & $0.95$ & $0.78$ & $0.82$ & $0.75$ & $0.68$ & $0.70$ & $0.81$ \\
 & \texttt{Qwen-2.5-32B} & $0.83$ & $0.97$ & $0.85$ & $0.94$ & $0.77$ & $0.94$ & $0.77$ & $0.90$ & $0.73$ & $0.93$ & $0.75$ & $0.84$ & $0.69$ & $0.72$ & $0.75$ & $0.83$ \\
 & \texttt{Qwen-2.5-72B} & $0.87$ & $0.99$ & $0.89$ & $0.96$ & $0.79$ & $0.96$ & $0.76$ & $0.92$ & $0.75$ & $0.95$ & $0.73$ & $0.85$ & $0.74$ & $0.73$ & $0.77$ & $0.88$ \\
\addlinespace
\multirow{3}{*}{SmolLM2} & \texttt{SmolLM2-135M} & $0.56$ & $0.84$ & $0.73$ & $0.90$ & $0.55$ & $0.74$ & $0.50$ & $0.82$ & $0.59$ & $0.72$ & $0.41$ & $0.62$ & $0.53$ & $0.59$ & $0.57$ & $0.53$ \\
 & \texttt{SmolLM2-360M} & $0.62$ & $0.88$ & $0.79$ & $0.72$ & $0.58$ & $0.77$ & $0.49$ & $0.82$ & $0.61$ & $0.71$ & $0.42$ & $0.62$ & $0.57$ & $0.68$ & $0.59$ & $0.66$ \\
 & \texttt{SmolLM2-1.7B} & $0.76$ & $0.96$ & $0.84$ & $0.82$ & $0.66$ & $0.94$ & $0.69$ & $0.89$ & $0.74$ & $0.86$ & $0.55$ & $0.78$ & $0.67$ & $0.74$ & $0.66$ & $0.85$ \\
\addlinespace
Mean & All 27 models & $0.78$ & $0.95$ & $0.82$ & $0.88$ & $0.70$ & $0.92$ & $0.70$ & $0.86$ & $0.71$ & $0.87$ & $0.63$ & $0.78$ & $0.66$ & $0.69$ & $0.68$ & $0.77$ \\
\bottomrule
\end{tabular}
\end{adjustbox}
\caption{\textbf{$\mathrm{AP}_{\Prob}$ by LLM and relation.} The average precision of $\score{\Prob}{Y}{X}$ for \textit{sound} versus \textit{unsound} arguments, computed separately within each \texttt{PopQA} relation on the held-out split; $n$ is the number of held-out arguments of the relation (the same for every LLM).}
\label{tab:ap-p-by-relation}
\end{table*}

\begin{table*}
\centering
\begin{adjustbox}{max width=\textwidth}
\begin{tabular}{@{}llcccccccccccccccc@{}}
\toprule
 &  & author & capital & capital of & color & composer & country & director & father & genre & mother & occupation & place of birth & producer & religion & screenwriter & sport \\

Family & Model & \footnotesize $n{=}120$ & \footnotesize $n{=}89$ & \footnotesize $n{=}78$ & \footnotesize $n{=}22$ & \footnotesize $n{=}130$ & \footnotesize $n{=}40$ & \footnotesize $n{=}126$ & \footnotesize $n{=}113$ & \footnotesize $n{=}121$ & \footnotesize $n{=}79$ & \footnotesize $n{=}82$ & \footnotesize $n{=}122$ & \footnotesize $n{=}129$ & \footnotesize $n{=}68$ & \footnotesize $n{=}138$ & \footnotesize $n{=}77$ \\
\midrule
\multirow{5}{*}{Gemma-3} & \texttt{Gemma-3-270M} & $0.61$ & $0.92$ & $0.88$ & $0.79$ & $0.65$ & $0.83$ & $0.67$ & $0.89$ & $0.66$ & $0.82$ & $0.57$ & $0.67$ & $0.53$ & $0.76$ & $0.60$ & $0.69$ \\
 & \texttt{Gemma-3-1B} & $0.72$ & $0.94$ & $0.93$ & $0.71$ & $0.64$ & $0.89$ & $0.71$ & $0.90$ & $0.67$ & $0.84$ & $0.45$ & $0.69$ & $0.59$ & $0.67$ & $0.63$ & $0.74$ \\
 & \texttt{Gemma-3-4B} & $0.87$ & $0.92$ & $0.97$ & $0.79$ & $0.79$ & $0.69$ & $0.76$ & $0.88$ & $0.70$ & $0.85$ & $0.59$ & $0.78$ & $0.73$ & $0.65$ & $0.73$ & $0.81$ \\
 & \texttt{Gemma-3-12B} & $0.84$ & $0.92$ & $0.97$ & $0.80$ & $0.81$ & $0.90$ & $0.80$ & $0.91$ & $0.76$ & $0.90$ & $0.65$ & $0.80$ & $0.75$ & $0.74$ & $0.80$ & $0.70$ \\
 & \texttt{Gemma-3-27B} & $0.89$ & $0.91$ & $0.97$ & $0.78$ & $0.78$ & $0.79$ & $0.79$ & $0.91$ & $0.67$ & $0.89$ & $0.60$ & $0.80$ & $0.74$ & $0.80$ & $0.80$ & $0.76$ \\
\addlinespace
\multirow{4}{*}{Llama-3.x} & \texttt{Llama-3.2-1B} & $0.82$ & $0.97$ & $0.98$ & $0.86$ & $0.76$ & $0.95$ & $0.81$ & $0.95$ & $0.80$ & $0.94$ & $0.65$ & $0.82$ & $0.75$ & $0.73$ & $0.74$ & $0.90$ \\
 & \texttt{Llama-3.2-3B} & $0.94$ & $0.95$ & $0.98$ & $0.95$ & $0.84$ & $0.97$ & $0.86$ & $0.95$ & $0.79$ & $0.97$ & $0.64$ & $0.84$ & $0.75$ & $0.69$ & $0.85$ & $0.79$ \\
 & \texttt{Llama-3.1-8B} & $0.94$ & $0.94$ & $0.99$ & $0.78$ & $0.88$ & $0.98$ & $0.90$ & $0.94$ & $0.78$ & $0.99$ & $0.69$ & $0.82$ & $0.84$ & $0.75$ & $0.87$ & $0.79$ \\
 & \texttt{Llama-3.3-70B} & $0.95$ & $0.95$ & $0.99$ & $0.88$ & $0.91$ & $0.94$ & $0.83$ & $0.96$ & $0.78$ & $0.98$ & $0.68$ & $0.88$ & $0.85$ & $0.71$ & $0.89$ & $0.75$ \\
\addlinespace
\multirow{4}{*}{OLMo-2} & \texttt{OLMo-2-1B} & $0.83$ & $0.96$ & $0.96$ & $0.69$ & $0.74$ & $0.93$ & $0.83$ & $0.91$ & $0.83$ & $0.94$ & $0.70$ & $0.82$ & $0.73$ & $0.80$ & $0.77$ & $0.84$ \\
 & \texttt{OLMo-2-7B} & $0.92$ & $0.93$ & $0.98$ & $0.80$ & $0.86$ & $0.93$ & $0.89$ & $0.95$ & $0.90$ & $0.95$ & $0.72$ & $0.84$ & $0.83$ & $0.79$ & $0.82$ & $0.80$ \\
 & \texttt{OLMo-2-13B} & $0.91$ & $0.95$ & $0.97$ & $0.90$ & $0.83$ & $0.96$ & $0.86$ & $0.96$ & $0.87$ & $0.92$ & $0.66$ & $0.71$ & $0.84$ & $0.75$ & $0.84$ & $0.76$ \\
 & \texttt{OLMo-2-32B} & $0.94$ & $0.96$ & $0.99$ & $0.89$ & $0.87$ & $0.96$ & $0.88$ & $0.96$ & $0.81$ & $0.99$ & $0.76$ & $0.84$ & $0.87$ & $0.80$ & $0.84$ & $0.81$ \\
\addlinespace
\multirow{4}{*}{Phi-3/4} & \texttt{Phi-3.5-3.8B} & $0.83$ & $0.95$ & $0.97$ & $0.79$ & $0.80$ & $0.92$ & $0.74$ & $0.94$ & $0.65$ & $0.92$ & $0.66$ & $0.81$ & $0.70$ & $0.67$ & $0.75$ & $0.81$ \\
 & \texttt{Phi-4-3.8B} & $0.89$ & $0.96$ & $0.99$ & $0.78$ & $0.74$ & $1.00$ & $0.84$ & $0.96$ & $0.83$ & $0.94$ & $0.63$ & $0.84$ & $0.75$ & $0.80$ & $0.81$ & $0.85$ \\
 & \texttt{Phi-3-14B} & $0.90$ & $0.97$ & $1.00$ & $0.91$ & $0.79$ & $0.94$ & $0.85$ & $0.96$ & $0.80$ & $0.94$ & $0.76$ & $0.80$ & $0.83$ & $0.74$ & $0.83$ & $0.85$ \\
 & \texttt{Phi-4-14B} & $0.92$ & $0.94$ & $0.99$ & $0.69$ & $0.89$ & $1.00$ & $0.86$ & $0.95$ & $0.86$ & $0.97$ & $0.87$ & $0.91$ & $0.85$ & $0.74$ & $0.85$ & $0.86$ \\
\addlinespace
\multirow{7}{*}{Qwen-2.5} & \texttt{Qwen-2.5-0.5B} & $0.66$ & $0.95$ & $0.92$ & $0.85$ & $0.71$ & $0.86$ & $0.64$ & $0.94$ & $0.75$ & $0.93$ & $0.49$ & $0.68$ & $0.55$ & $0.76$ & $0.69$ & $0.74$ \\
 & \texttt{Qwen-2.5-1.5B} & $0.82$ & $0.95$ & $0.97$ & $0.84$ & $0.75$ & $0.98$ & $0.76$ & $0.93$ & $0.78$ & $0.91$ & $0.55$ & $0.81$ & $0.66$ & $0.70$ & $0.74$ & $0.86$ \\
 & \texttt{Qwen-2.5-3B} & $0.85$ & $0.93$ & $1.00$ & $0.89$ & $0.74$ & $0.90$ & $0.78$ & $0.91$ & $0.79$ & $0.96$ & $0.59$ & $0.81$ & $0.72$ & $0.75$ & $0.75$ & $0.81$ \\
 & \texttt{Qwen-2.5-7B} & $0.86$ & $0.92$ & $0.97$ & $0.74$ & $0.75$ & $0.86$ & $0.81$ & $0.92$ & $0.79$ & $0.95$ & $0.54$ & $0.78$ & $0.72$ & $0.75$ & $0.78$ & $0.83$ \\
 & \texttt{Qwen-2.5-14B} & $0.90$ & $0.90$ & $0.96$ & $0.72$ & $0.84$ & $0.76$ & $0.75$ & $0.95$ & $0.77$ & $0.93$ & $0.67$ & $0.79$ & $0.75$ & $0.70$ & $0.79$ & $0.69$ \\
 & \texttt{Qwen-2.5-32B} & $0.86$ & $0.89$ & $0.96$ & $0.80$ & $0.81$ & $0.89$ & $0.84$ & $0.91$ & $0.76$ & $0.93$ & $0.60$ & $0.80$ & $0.79$ & $0.71$ & $0.79$ & $0.79$ \\
 & \texttt{Qwen-2.5-72B} & $0.92$ & $0.94$ & $0.98$ & $0.95$ & $0.83$ & $0.92$ & $0.84$ & $0.95$ & $0.78$ & $0.94$ & $0.67$ & $0.82$ & $0.82$ & $0.77$ & $0.81$ & $0.82$ \\
\addlinespace
\multirow{3}{*}{SmolLM2} & \texttt{SmolLM2-135M} & $0.58$ & $0.88$ & $0.92$ & $0.83$ & $0.66$ & $0.87$ & $0.60$ & $0.90$ & $0.64$ & $0.92$ & $0.61$ & $0.68$ & $0.53$ & $0.78$ & $0.59$ & $0.74$ \\
 & \texttt{SmolLM2-360M} & $0.75$ & $0.94$ & $0.94$ & $0.82$ & $0.72$ & $0.90$ & $0.60$ & $0.92$ & $0.70$ & $0.93$ & $0.58$ & $0.77$ & $0.62$ & $0.76$ & $0.66$ & $0.82$ \\
 & \texttt{SmolLM2-1.7B} & $0.89$ & $0.95$ & $0.98$ & $0.87$ & $0.75$ & $0.93$ & $0.77$ & $0.96$ & $0.81$ & $0.97$ & $0.68$ & $0.76$ & $0.73$ & $0.79$ & $0.82$ & $0.85$ \\
\addlinespace
Mean & All 27 models & $0.84$ & $0.94$ & $0.97$ & $0.82$ & $0.78$ & $0.91$ & $0.79$ & $0.93$ & $0.77$ & $0.93$ & $0.64$ & $0.79$ & $0.73$ & $0.74$ & $0.77$ & $0.80$ \\
\bottomrule
\end{tabular}
\end{adjustbox}
\caption{\textbf{$\mathrm{AP}_{\Rel}$ by LLM and relation.} Average precision of $\scorem{\Rel}{Y}{X}$ for \textit{sound} versus \textit{unsound} arguments, computed separately within each \texttt{PopQA} relation on the held-out split; $n$ is the number of held-out arguments of the relation (the same for every LLM).}
\label{tab:ap-r-by-relation}
\end{table*}

\end{appendices}

\end{document}